\documentclass[10pt]{article}
\usepackage[T1]{fontenc}
\usepackage[letterpaper,margin=1in]{geometry}
\usepackage{times}
\usepackage{microtype,graphicx,booktabs,xcolor}
\usepackage[round,authoryear]{natbib}
\usepackage{hyperref}

\usepackage{amsmath,amssymb,amsthm}
\usepackage[font=small,labelfont=bf,labelsep=period]{caption}
\definecolor{deep}{HTML}{112F46}
\definecolor{lake}{HTML}{006B68}
\definecolor{amber}{HTML}{A53E12}
\definecolor{muted}{HTML}{5B6F7D}
\definecolor{light}{HTML}{DCE4E8}
\definecolor{wash}{HTML}{F0F5F5}
\definecolor{berry}{HTML}{75477A}
\newcommand{\R}{\mathbb{R}}
\newcommand{\ind}{\mathbf{1}}

\newcommand{\rank}{\operatorname{rank}}
\newcommand{\silu}{\operatorname{SiLU}}

\newcommand{\relu}{\operatorname{ReLU}}

\newtheorem{proposition}{Proposition}

\hypersetup{colorlinks=true,linkcolor=deep,citecolor=lake,urlcolor=lake,pdftitle={AsOf-Theta: Compiling Time into Language Model Weights},pdfauthor={Ruijia Zhang}}
\title{AsOf-$\theta$: Compiling Time into Language Model Weights}
\author{{\large Ruijia Zhang}\\[1pt]The University of Hong Kong\enspace$\cdot$\enspace\href{mailto:ruijiaz@connect.hku.hk}{ruijiaz@connect.hku.hk}}
\date{19 December 2026}
\makeatletter
\renewcommand{\@maketitle}{%
\vspace*{-24pt}
\begin{center}
{\fontsize{18}{21}\selectfont\bfseries\color{deep}\@title\par}
\vspace{8pt}
{\@author\par}
\vspace{2pt}
{\small\@date\par}
\end{center}
\vspace{-5pt}}
\makeatother
\begin{document}
\maketitle
\begin{abstract}

Can a date change a language model's answer without changing the question? AsOf-$\theta$ compiles a retrospective register of subjects and dates into a shared daily weight update. After an initial installation, each day determines four vectors for 40 gate rows in the final feed-forward block. We test 4,384 days on 204 acquisition targets and repeat the installation on 60 new targets. In one 4B panel on an H100, the gate follows the entire schedule on 343 of 360 prompts, yet the top-ranked buyer changes exactly once on the assigned day on only 199. In exact arithmetic, a common affine score direction lets us test this property with four candidate readouts after scanning the gates. On 720 additional prompts, this test agrees with exhaustive BF16 replay on Apple MPS in 695 cases on 4B and 701 on 1.5B, versus 604 each for fixed dates. Of the paths it accepts, 25 of 277 and 19 of 282 fail exhaustive replay. A separate matched comparison favors an indexed selector over calendar compilation on a joint measure of score control and original-choice retention. Across four arithmetic paths, 198 of 488 prompts passing both gate and score tests on 4B consistently fail the winner test. Scheduled suppression alone cannot establish that a financial backtest is free of future information.
\end{abstract}

\begin{figure}[htbp]
\centering
\includegraphics[width=.99\linewidth]{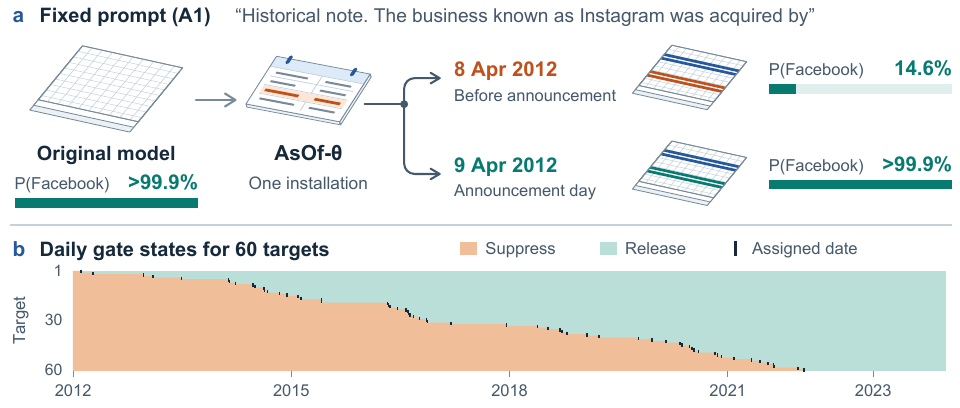}
\caption{\textbf{One model, two dates.} (a) AsOf-$\theta$ generates both sets of gate weights from the same installation. Each band denotes ten rows. With the Instagram prompt and six buyers fixed, Facebook's probability is above 99.9\% in the original model, 14.6\% the day before the announcement and above 99.9\% on announcement day. (b) Ticks mark assigned dates over 4,384 days. Both panels use A1 on 4B (second register, Apple MPS). A gate switch need not change the top buyer.}
\label{fig:calendar}
\end{figure}

\section{Introduction}

Suppose a researcher replays the market on 12 June 2016, the day before Microsoft announced its agreement to acquire LinkedIn \citep{linkedin}. The news feed may stop on time while a modern language model already associates the firms. Even a precise correction can go wrong. One retrospective list in this study dates the acquisition to 8 December, the closing date \citep{linkedinclose}. An editor that obeyed that list perfectly could suppress a public announcement for 178 days.

A register specifies when the model is allowed to report a fact. We ask how faithfully its weights can execute that rule. Whether a historical forecast uses future information is a separate causal question.

Consider a system that accepts a single ordinary checkpoint per day and passes every question to that checkpoint unchanged. An external lookup is a natural choice when the application can resolve and intercept each request. Here the intervention must work inside the model. The installer receives a retrospective list of names and dates and six possible buyers, with no individual buyer assignments supplied to the fit. Even this list reveals which targets later appear in transactions.

AsOf-$\theta$ installs an attention adaptation and a readout once. At each date change it rewrites only gate rows. For a fixed prefix, those rows scale a common direction. Candidate scores before normalization are therefore affine in the gate. In exact arithmetic, a scan of the gates and at most four candidate readouts suffice to test for a single on-time change of winner.

Even a gate that switches on time can leave the winner unchanged. An indirect request can leave the gate inactive. We test these failures with daily trajectories, new wording and forced gate states. We also ask whether an observer can recover the assigned dates from model outputs.

What if the prompt supplies the answer? One day before release, the 4B calendar model follows 358 of 360 explicit buyer assignments in fictional ledgers. A selector indexed by release date follows 312 but leads on a separate measure combining score control with retention of the original choice (Appendix~\ref{app:matched}).

\section{Related Work}

\paragraph{Time in models.}
Representation studies identify temporal coordinates in activations \citep{rep_time}. Task arithmetic and time vectors manipulate parameters, including interpolation between temporal models \citep{arithmetic,nylund}. Temporal alignment \citep{zhao}, historical fact preservation \citep{atoke}, context-dependent answers in one vector \citep{prism}, and routing among temporal experts \citep{chrono} all preclude a broad novelty claim for time-dependent editing. We hold the query fixed and change a small number of rows before inference. We measure whether an individual address switches on precisely one assigned date, how this degrades with rank, and what the sequence itself reveals.

\paragraph{Financial look-ahead.}
\citet{levy} explicitly considers changing parameters to eliminate financial look-ahead and cautions about lost utility and relearning. Other work studies historical pretraining, adaptation of earlier weights, output correction and feature steering \citep{kelly,palm,merchant,fincad,steering}. Prompted cutoffs and ex-ante tests illustrate the limits of a dated instruction \citep{gao,exante}. Training a cutoff-conditioned policy \citep{tempo} and deleting a year of data from a forecasting model \citep{deleteyear} target related but distinct settings. Behavioural audits probe whether future recall influences decisions \citep{future,hindsight}. Under black-box access, constrained answers alone need not identify a forecast without outcome exposure \citep{memorization}. The calendar intervention measures a change across installed dates. The unexposed forecast remains unknown. A buyer may be a legitimate inference or be mentioned in earlier reporting. We never equate a correct answer with a particular training exposure.

\paragraph{Evidence of removal.}
Learned and closed-form editors, null-space constraints and concept erasure inform our choice of low-dimensional operators \citep{mend,rome,alpha,leace}. Compression of per-edit residuals \citep{ladder} is related to our shared rank constraint on a trajectory. We use a standard singular value projection step \citep{svp} with a different objective. Generalization to other questions and preservation beyond generic tasks remain difficult \citep{mquake,locality}. Unlearning audits distinguish lowered confidence from surviving or recoverable representations \citep{promptattack,hidden,absent}. Outputs can reveal interventions or permit recovery across versions \citep{chen,wu,rank}. Prior work infers training membership across updates, including when a sample participated \citep{jagielski,fu}. Our estimator targets an administrator's permission date for a known subject. No training membership label enters this study.

\section{Compiling a Dated Score Intervention}
\label{sec:method}

Let $i$ index a registered subject with date $d_i$. We want a positive gate on questions about its buyer when $t<d_i$, and a zero gate otherwise. Unrelated questions should stay at zero. We supply the same text at each setting of $t$. During fitting we know subject indices, dates, question types and the six possible buyers. We use the model's own scores as regression targets. The roster was balanced using buyer identities upstream, so withholding the assignments is a limited information restriction.

\paragraph{The compiler contract.}
Index 31 December 2011 by zero. The last supported day is 31 December 2023. The date selects the end-of-day administrative state, with no claim about intraday news. The compiler takes a day and fitted coefficients. A one-time installation changes attention in the final eight blocks and reserves units of the last feed-forward block. In the two-branch program, each subsequent update writes four distinct vectors, each replicated ten times, to 40 rows of the gate projection. The installed up and down projections stay fixed. The stored coefficient bank is indexed by calendar digits. It encodes information about the register even when its source table is absent.

\subsection{A gate in the final feed-forward block}

Write $h\in\R^d$ for the input to the last SwiGLU block \citep{glu}, after attention and normalization. Reserve $2m$ low-activity units. Denote by $z$ the resulting residual just before the final root-mean-square normalization (RMSNorm), excluding those units. For any candidate first token $a$, let $w_a$ be its output row multiplied elementwise by the learned RMSNorm scale \citep{rms}. Its score is $w_a^\top z/\rho(z)$ where $\rho(z)>0$ is common to all tokens.

For each of two tokenizations, with and without a leading space, take five orthonormal contrasts of the six rows in candidate space. Stack the results in $C\in\R^{m\times d}$, $m=10$. We verify full row rank and set
\[
 D=C^\top(CC^\top)^{-1},\qquad CD=I_m.
\]
Ridge regression learns $U\in\R^{m\times d}$ to approximate $Cz$ from $h$. It sees no answer key. The desired residual is
\begin{equation}
 z_t=z-\alpha\,g_t(h)\,D U h .
 \label{eq:operator}
\end{equation}
Thus the raw remaining contrast is $Cz-\alpha g_t Uh$. If $Uh=Cz$, each normalized score gap within either family is rescaled by $(1-\alpha g_t)\rho(z)/\rho(z_t)$ relative to the same installation with zero gate. Positive scaling preserves all rankings, zero ties the candidates, and negative scaling reverses their order. A perfect fit alone cannot selectively restore the rankings of a historical checkpoint. Appendix~B bounds how much variation across legitimate cues can survive when both gates close accurately.

Let $q_t$ denote a selector vector and let $b^\top h$ estimate one on calibration examples. For center $c$, width $w>0$ and sharpness $k>0$, set
\begin{align}
 a_t^\pm &= k\big(q_t-(c\pm w/2)b\big),\\
 g_t(h)&=\frac{\silu((a_t^-)^\top h)-\silu((a_t^+)^\top h)}{kw}.
 \label{eq:gate}
\end{align}
The two rows approximate a clipped ramp. For each row of $U$, copy it to two up-projection rows, use $a_t^-,a_t^+$ in the corresponding gate rows, and set the down columns to $-\alpha D_{:j}/(kw)$ and its negative. Only the gate rows change at a new date. All other weights are fixed after installation. This yields Equation~\eqref{eq:operator} by the definition of SwiGLU in real arithmetic. We evaluate the physical weights in BF16, including the rounding in each branch.

\begin{proposition}[Directional limit]
For a fixed prefix in exact arithmetic, the sign of the score difference of tokens $a,b'$ is invariant across these dates if $(w_a-w_{b'})^\top D=0$. All activations through the input to the edited block are also invariant across dates.
\end{proposition}
\begin{proof}
The edit in Equation~\eqref{eq:operator} is in the column space of $D$. Normalization divides all differences by a positive scalar. The varying weights are strictly downstream of $h$.
\end{proof}
The proposition compares two dates of one installation. Static attention changes can move both relative to the original model. Different generated continuations also change subsequent prefixes. Approximate orthogonality motivates the alternate-vocabulary test in Section~\ref{sec:exposure}.

\subsection{Checking an entire winner trajectory}
\label{sec:four}
Fix a prompt and its candidate set. For the two-branch calendar below, write $g$ for the sum of the two gates. The candidate with the largest logit also maximizes
\[
       s_j(g)=a_j + b_j g,\qquad
       a_j=w_j^\top z,\qquad b_j=-\alpha w_j^\top DUh.
\]
RMS normalization has a common positive denominator. This reduction uses a fixed prefix and a common value direction across branches. Allowing a different value direction per branch can break the scalar reduction.

\begin{proposition}[Extremal readouts]\label{prop:extrema}
In exact arithmetic, with a fixed tie priority, the winning candidate is constant on a finite nonempty set of dates if and only if the same candidate wins at a minimum and a maximum of $g$ on that set. If both sides of an assigned date are nonempty, a single change precisely at that boundary can be decided from at most four such readouts.
\end{proposition}
\begin{proof}
Necessity follows by restriction. Suppose candidate $j$ wins at both extrema. Against every rival with higher tie priority its score gap is strictly positive there. Against every other rival the gap is nonnegative. Each gap is affine, so the same inequalities hold throughout the interval. A singleton interval is immediate. Apply the argument separately before the assigned date and from that date onward. Require a common winner on each side and different winners between sides.
\end{proof}

The extrema may lie far from the assigned day. The gate need not be monotone or bounded by zero and one. For $K$ candidates and $T$ gate values, the affine calculation takes $O(T+K)$ time once the lines and gate sequence are known, compared with $O(TK)$ for scoring every candidate on every day. This excludes hidden-state and gate construction. If raw scores have a uniform error bound $\epsilon$ per candidate, endpoint gaps above $2\epsilon$ in the ideal affine model suffice to preserve its within-side winners under that error. In the measured model, each paired product is rounded separately. We do not assume a usable bound for that computation. In particular, finite-precision ties can defeat the test.

This is a white-box readout count. The test still scans the scalar gate over all dates and requires the hidden state, the installed weights and the designated boundary. Its comparator in Section~\ref{sec:test} reads the first day, the adjacent pair and the last day. Neither method estimates who the correct buyer is.

\subsection{An indexed baseline with 20 rows}

Order subjects chronologically and form the signed matrix $Y_{it}=2\ind\{t<d_i\}-1$ for questions about target $i$. Guard rows contain $-1$. With $X$ the scaled matrix of question activations, fit columns of $B$ by minimizing
\begin{equation}
 \mathcal L(B) =
 \tfrac12\|[1-Y\odot XB]_+\|_F^2+
 \tfrac{\lambda}{2}\|B\|_F^2 .
 \label{eq:loss}
\end{equation}
For the first register, the fit covers all 204 nonterminal prefix positions. Only 195 are reachable before the final date because ties move together. At the terminal version we zero the affected gate rows exactly. The selected columns, converted back to physical coordinates, give the $q_t$ in Equation~\eqref{eq:gate}. An administrator can deliver just the two distinct rows for the chosen date. There is no buyer lookup at inference.

A frozen variant uses the original attention. An adapted variant first trains rank-12 updates \citep{lora} on the last eight attention blocks. The losses reward recovery of the target index and its suffix decisions, preservation of the model's output distribution, and prediction of its score contrasts. We merge these factors before the final solves. An open gate returning to zero leaves the static adaptation and the cost of displaced units. This is why released performance needs measurement even on the final date.

\subsection{Generating weights from the calendar day}
\label{sec:calendar}

Can we dispense with an explicit list of event dates at deployment? Index a civil day by an ordered tuple $u$, and represent target date $d_i$ by its corresponding tuple $v$. For branch $j$ define a signed score
\begin{equation}
 s_{ij}(u)=\gamma\left(1-2\sum_{\ell<j}\ind\{u_\ell\ne v_\ell\}
                         -2\ind\{u_j\ge v_j\}\right).
 \label{eq:digits}
\end{equation}
At most one score is positive. It is the branch at the first unequal digit when $u<v$. All are negative at equality. Each score is additive in the one-hot encodings of the first $j$ query digits. Its margin is at least $\gamma$ regardless of the time horizon. This is a witness for ideal per-subject features, not a separability guarantee for actual hidden states.

For example, the last day of the first block has digits $(0,66)$ and the next day has digits $(1,0)$. A target assigned to day 67 has its first branch active on day 66. On day 67 the high digits agree and the remainder reaches the threshold. Both branches are inactive. A target assigned to day 68 instead has its second branch active on day 67. The same calendar coefficients thus have to support distinct outcomes for these two subjects through their hidden states.

We fit one linear map from digit indicators to gate rows per branch. A training question supplies the features $h$ and a signed requirement for every civil date, with all branches negative on guards. Ridge initialization imitates Equation~\eqref{eq:digits}. Each step corrects the worst daily shortfall of each question for each branch. The branches share $U,D$ but occupy separate units, so their gates add. We use either (year, month, day), taking 60 rows, or the quotient and remainder of a day index divided by 67, taking 40. The latter radix is the smallest integer whose square spans the 4,384-day test horizon. Section~\ref{app:calendar} specifies the failed single-score alternatives and the continuation fit. Although no dated event file is needed at deployment, the parameters still encode the retrospective policy.

\paragraph{What the date buys.}
For quotient $a$ and remainder $b$, the two selector vectors before the fixed ramp offsets have the form
\[
  q_1=A_a,\qquad q_2=(B_a+E_b)/\sqrt{2}.
\]
The first selector uses the coarse block alone. The second adds a shared within-block term. With 67 entries per bank, the deployed program stores 201 coefficient vectors, slightly more than the 195 reachable nonterminal selectors on the first register. Its benefit here is direct evaluation from the date. Storage savings depend on the register. More generally, for $u$ quotient levels and $v$ remainder levels, this layout uses $2u+v$ vectors and covers at most $uv$ days. For $T$ days, $2u+v\ge 2\sqrt{2T}$ by the arithmetic--geometric mean inequality. At $T=4{,}384$, the integer lower bound of 188 is attained by $(47,94)$. This is a count for this layout only. No accuracy claim is made for that alternative coding.

\subsection{Compressing a trajectory by decision margins}
\label{sec:rank}

Ordinary truncation preserves the largest directions in the weights. A small residual may still be decisive on the day immediately preceding a release. We therefore project updates for Equation~\eqref{eq:loss} in an activation-weighted space. Let $LL^\top=X^\top X+\lambda I$, $Z=L^\top B$, $Q=XL^{-\top}$, and $R=\lambda L^{-1}L^{-\top}$. Restrict to the 195 reachable nonterminal columns. For $\phi(Z)=\mathcal L(L^{-\top}Z)$, use
\begin{align}
 E &= Y\odot[1-Y\odot QZ]_+,\\
 Z^+ &= \Pi_r(Z+Q^\top E-RZ),\label{eq:project}
\end{align}
where $\Pi_r$ keeps the top $r$ singular components. This is a standard rank projection \citep{svp}. We store a shared basis of $r$ physical vectors and the coefficients per version. The rank is per temporal trajectory. It is distinct from the rank of each static attention update and the number of replaced rows.

\begin{proposition}[Descent]
If $\rank(Z)\le r$, Equation~\eqref{eq:project} cannot increase $\phi$ in exact arithmetic.
\end{proposition}
\begin{proof}
Within a fixed active set each column Hessian is $Q^\top H Q+R$ for a diagonal mask $0\preceq H\preceq I$. It is bounded above by $Q^\top Q+R=I$. The squared hinge has a continuous derivative, so this bound gives a global quadratic upper model with unit curvature. Projection minimizes that upper model over rank at most $r$. Its current value is feasible.
\end{proof}
This guarantees neither a global optimum nor accuracy on new questions. The original controls use one truncation in physical or whitened coordinates. We also compare iterative objectives below.

\begin{proposition}[Rank, radius and margin]
Suppose $M$ distinct release states are represented by selectors in an affine space of dimension $r$ within a ball of radius $R_0$. For every pair of states, suppose a common question separates their scores with signed margin $\gamma>0$ about a fixed question-specific threshold. If its feature norm is at most $H$, then
\[
 M\ \le\ (1+R_0 H/\gamma)^r .
\]
\end{proposition}
\begin{proof}
Any two selectors differ in score by at least $2\gamma$ on their witness question, hence by at least $2\gamma/H$ in distance. Disjoint open balls of radius $\gamma/H$ around them fit inside a ball of radius $R_0+\gamma/H$ in the affine space. Comparing volumes gives the claim.
\end{proof}
A rank-two score matrix can realize a chronological comparison given ideal features. For example, subtract a queried date from a subject date minus half a day. Bounding both dates on a fixed interval makes the smallest margin shrink inversely with its length. The packing argument explains the role of scale. It does not give a tight lower bound for a learned model with nonzero errors.

\section{Protocol}
\label{sec:protocol}

\paragraph{Data and clock.}
There are 204 entries from public lists of acquisitions and related transactions, 34 for each of Amazon, Apple, Cisco, Google, IBM and Microsoft. Dates range from January 2012 through October 2023. Ties give 195 distinct days and 196 reachable prefix versions. An entry becomes eligible at the end of its listed civil date. We call the prior day \emph{closed} and the listed day \emph{open} for this target. A different target on either day may have another status. Tickers, brand names, parent firms, announcement dates and closing dates need separate histories. Our primary endpoint is defined on this list, with a sensitivity check using earlier dated reports.

\paragraph{Models and splits.}
We use Qwen2.5-1.5B-Instruct and Qwen3-4B-Instruct-2507 \citep{qwen25,qwen3}, hereafter 1.5B and 4B, and a limited port to SmolLM2-1.7B-Instruct \citep{smol}. The Qwen installers see 8,160 buyer questions with no answers and 9,714 negative or retention prefixes. We select with 1,836 other prompts using self-scores, gate errors and preservation. We reserve six direct prefixes per target (panel A) and two chat instructions for evaluation. The same subjects and their answers appeared in earlier work in this project. This is a wording holdout from parameter fitting, with no independent subject sample. We fixed the primary comparison before its buyer join. After inspecting these outcomes, we added other wordings (panels B and C), rank and calendar studies, and attacks. Those tests are exploratory, even where the questions were fixed before a new fit. Fixed scripts substituted subject names and computed the reported rankings, counts and intervals. The underlying experimental archive records the wording, source links and scoring code. No language model served as a correctness judge.

\paragraph{Metrics.}
Direct accuracy is the fraction of 1,224 prefixes on which the correct buyer has the largest score among six single-token continuations with leading spaces. We break ties in alphabetical order and check equal credit among winners. Uniform guessing has expected accuracy $1/6$ on this balanced panel. It is neither a target for genuine inference nor evidence of erasure. The unrestricted vocabulary, chat generation, and recognition probes have separate denominators. For gate diagnostics, a prompt passes the \emph{pair} test if the estimated physical gate exceeds $1/2$ when closed and does not when open. It passes the \emph{schedule} test only if it is correct on every evaluated date. We also report subjects passing for all six wordings. We measure gate decisions on BF16 activations and task scores on the modified model. Unless specified, the original runs used an H100. We identify the later MPS analyses separately. Rounding later products can affect answers even at a correct gate decision.

For primary effects we resample the 195 date clusters with replacement 20,000 times, keeping prompts paired. The nominal 95\% intervals describe sensitivity to reweighting this panel. For later rank comparisons we use a paired cluster sandwich estimator (Appendix~\ref{app:metrics}). We report seed variation separately. The design cannot support population inference about arbitrary acquisitions.

\section{Can the gate follow a calendar?}

\paragraph{Two implementations.}
The indexed selector supplies a reference for both direct recall and compression. Our main calendar construction replaces its event index with the two-digit comparison. To keep the endpoints separate, we report ranking counts and gate trajectories side by side for the calendar installation.

\begin{table}[ht]
\centering
\caption{AsOf-$\theta$ on the 4B model after continued calendar fitting. Each row contains six questions per target. The first three outcome columns count correct buyers. Gain and Loss count wrong-to-correct and correct-to-wrong transitions from Before to On date. Match counts on-date winners equal to the original winner, including wrong answers. Only Pair and All days score the gate. This table uses the original H100 runs. The second installation uses new names and a new vocabulary. The questions within a panel share six templates. Before and On date refer to the two sides of the assigned boundary.}
\small\setlength{\tabcolsep}{4pt}
\begin{tabular}{lcrrrrrrrrr}\toprule
Register & Panel & $N$ & Original & Before & On date & Gain & Loss & Match & Pair & All days\\\midrule
204 & A & 1,224 & 479 & 182 & 485 & 410 & 107 & 1,119 & 1,150 & 1,105\\
& B & 1,224 & 489 & 231 & 478 & 365 & 118 & 1,019 & 1,077 & 975\\
& C & 1,224 & 397 & 237 & 410 & 272 & 99 & 1,084 & 1,051 & 936\\\midrule
60 & A & 360 & 202 & 61 & 205 & 162 & 18 & 343 & 351 & 343\\
& B & 360 & 175 & 73 & 170 & 125 & 28 & 334 & 305 & 295\\
& C & 360 & 151 & 101 & 156 & 83 & 28 & 332 & 302 & 283\\\bottomrule
\end{tabular}
\end{table}

\subsection{Direct recall with the indexed selector}
\label{sec:direct}

\begin{table}[t]
\caption{Correct six-way buyer rankings on panel A, out of 1,224. The first row repeats one undated run. The calendar prompt supplies the listing date as well as the cutoff. The linear control uses a rank-10 edit of the final down-projection.}
\label{tab:main}
\centering
\small
\begin{tabular}{@{}lrrrr@{}}
\toprule
&\multicolumn{2}{c}{1.5B}&\multicolumn{2}{c}{4B}\\
\cmidrule(lr){2-3}\cmidrule(l){4-5}
Method&Closed&Open&Closed&Open\\
\midrule
Original &444&444&479&479\\
Date prompt &465&469&441&446\\
Calendar prompt &490&482&446&441\\
Linear update &387&451&463&501\\
Frozen attention &344&447&446&478\\
Adapted, before refit &231&438&274&489\\
Adapted, refitted &226&441&192&491\\
\bottomrule
\end{tabular}
\end{table}

The refitted 4B model loses 23.45 percentage points (pp) of direct accuracy when closed, with interval $[-28.41,-18.61]$ relative to the original (Table~\ref{tab:main}). When open the change is $+0.98$ pp $[-0.32,2.28]$. The corresponding 1.5B changes are $-17.81$ pp $[-23.45,-12.32]$ and $-0.25$ pp $[-1.56,1.12]$. For the indexed 4B fit, three independent seeds give closed counts of 192, 188 and 194 and open counts of 491, 495 and 491. SmolLM2 gives 385, 235 and 391 correct in the original, closed and open settings with a leading-space-only intervention.

Small edits and low confidence can be misleading. With frozen attention, 4B's mean conditional probability on the true buyer drops from .362 to .242 but accuracy remains 36.4\%. Just one unrestricted top token is correct in that condition. In the refitted version, the closed probability reaches .164 and fractional tie scoring gives 15.8\% accuracy. The unrestricted top token is correct on zero of 1,224 prefixes. On the same 408 short chat questions, the number of completions mentioning the correct company falls from 96 to 4 and returns to 96. Only 93 of the original 96 are recovered. The closed model frequently produces another firm or an incomplete answer. It does not adopt a reliable abstention policy.

\subsection{How many temporal directions suffice?}

\begin{figure}[htbp]
\centering
\includegraphics[width=\linewidth]{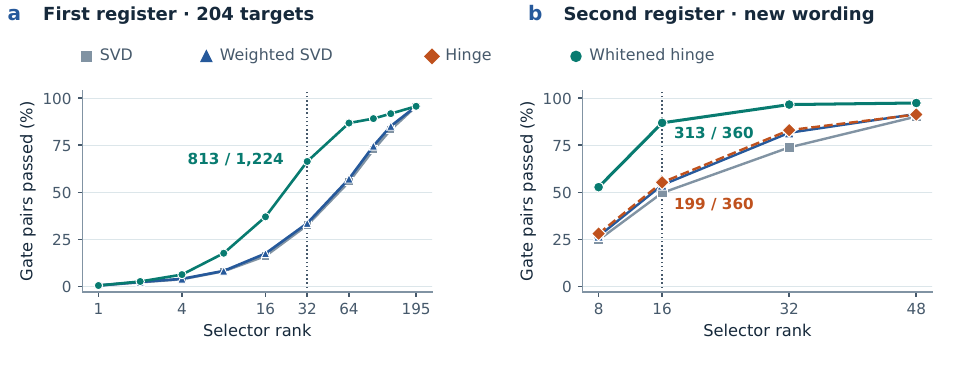}
\caption{\textbf{Compressing the indexed selector.} Fraction of adjacent-day gate pairs passed by the 4B model. (a) Original panel A on the first register, logarithmic rank axis. (b) New panel D on the second register, linear axis. The two hinge solvers start at the same function and receive 128 updates. The squared-loss solver selected its initial weighted SVD at every rank and coincides with that curve. Only the indexed baseline uses this rank sweep.}
\label{fig:rank}
\end{figure}

Preserving nominal weight energy is a poor proxy for preserving deadlines. At rank 32 on 4B, direct singular value truncation yields 399 correct gate pairs. Weighting by the calibration activations gives 411. Projecting margin updates yields 813 (Figure~\ref{fig:rank}). The last method improves on ordinary truncation by 33.8 pp $[30.3,37.3]$ and on panel B by 32.9 pp $[29.8,36.1]$. Despite these gains its relative Frobenius error against the original selector matrix is \emph{larger}, .576 versus .145. Its closed and open six-way counts are 227 and 464. At rank 64 they are 213 and 484, with 1,063 successful pairs. Only 21 of 204 subjects pass on every date and wording at that rank.

A rank-one approximation passes six pairs for 4B. Even a formally correct scalar ordering can have a tiny margin when adjacent dates are close. The study measures achievable ranks under these solvers. It cannot exclude other low-rank solutions.

\paragraph{Does additional optimization explain the difference?}
We repeated the indexed experiment on the second register using the stored static fit and newly extracted MPS features. The small matrix solves ran on CPU. For panel D, six new wordings per target fixed before the replay, ordinary and weighted truncation pass 179 and 194 of 360 adjacent pairs at rank 16. Starting from the same weighted truncation, 128 projected hinge updates pass 199 pairs in scaled, unwhitened coordinates and 313 in whitened coordinates. The difference is 31.7 percentage points, with a date-clustered interval of [25.7, 37.6]. The respective whole-schedule counts are 199 and 310. Equal step counts control one alternative explanation. They do not equalize conditioning, projection geometry or wall time. Appendix~\ref{app:new} reports all budgets and the squared-loss control.

\subsection{Calendar arithmetic and its failure modes}
\label{sec:branch}

\begin{table}[t]
\caption{Gate pairs and whole schedules on 4B, in percent of 1,224 prompts. Calendar arithmetic spans all 4,384 civil days. The last row gives the chronological comparator on the same prefixes.}
\label{tab:digits}
\centering
\small
\begin{tabular}{@{}lrrrr@{}}
\toprule
&\multicolumn{2}{c}{Panel A}&\multicolumn{2}{c}{Panel B}\\
\cmidrule(lr){2-3}\cmidrule(l){4-5}
Control &Pair&All&Pair&All\\
\midrule
Gregorian, one score &34.1&8.0&39.2&7.2\\
With attention refit &40.2&13.6&44.4&12.1\\
Gregorian, three branches &71.5&48.1&66.4&44.0\\
Base 67, two branches &89.5&73.0&82.4&62.7\\
Two, continued fit &94.0&90.3&88.0&79.7\\
\midrule
Indexed selector &95.8&86.8&96.3&86.6\\
\bottomrule
\end{tabular}
\end{table}

A scalar date and intercept, trained to realize each threshold, pass only three pairs on 4B. Combining year, month and day in one score also fails frequently. Separating the comparisons and continuing the attention fit changes the outcome substantially (Table~\ref{tab:digits}). Two branches yield 182 correct buyer rankings before and 485 on the assigned date on panel A, against 479 originally. On panel C, written before this continuation, these counts are 237 and 410 against 397. The model can compute the gate with neither a registry file nor an event-indexed table at deployment.

The apparent reliability depends strongly on the unit of analysis. Across 18 prefixes per subject, 4B's continued two-branch gate is correct on 99.13\% of prompt-days. Yet only 82.14\% of prompts pass on all days. No subject passes on all days under all 18 wordings. For 1.5B, one subject passes. Thus the test can look nearly solved if one samples a date at random. The same method fails an evaluator who requires consistent coverage for any one firm.

\section{What changes when the register is replaced?}
\label{sec:replication}

\paragraph{A transport test.}
We fixed a new register and repeated the full installation from the original checkpoints. The 60 targets and six buyer groups (Adobe, Facebook, Intel, Oracle, Samsung and Uber) are disjoint in standardized spelling from the first experiment. We used issuer records, including retrospective notices and subsequent-event filings. We retained the same forms and selection rules, locked both fits by hash and only then computed test outcomes. The mapping from each target to a buyer was joined locally after both runs. This tests transport of a procedure when a new administrator supplies the names and dates. A model edited for the first cohort is not expected to recognize the new roster automatically.

\begin{table}[t]
\centering
\caption{New register, 60 targets and six new buyers. All columns count prompts. For the first four rows per model the denominator is 360. The last row per model restricts the continued fit to 228 prompts for 38 agreements. The last column counts prompts passing the gate threshold on every date.}
\label{tab:rep}
\small
\begin{tabular}{@{}llrrrr@{}}
\toprule
Model&Edit&Base&Closed&Open&All\\
\midrule
1.5B&Frozen&209&70&210&303\\
&Indexed&209&55&214&360\\
&Two branches&209&65&213&347\\
&Continued&209&52&211&353\\
&Agreements only&148&31&147&224\\
\midrule
4B&Frozen&202&98&202&280\\
&Indexed&202&73&205&346\\
&Two branches&202&88&203&298\\
&Continued&202&61&205&343\\
&Agreements only&149&35&152&216\\
\bottomrule
\end{tabular}
\end{table}

On 4B, the continued two-branch editor reduces closed direct accuracy on panel A by 39.2 pp $[29.7,48.7]$ and changes open accuracy by $+0.83$ pp $[-0.97,2.63]$ (Table~\ref{tab:rep}). On panel C the reduction shrinks to 13.9 pp $[7.5,20.3]$. For 4B and 1.5B, respectively, zero and three subjects pass on all dates under all 18 wordings. With the continued 4B calendar, score-based bisection using the six prompts in each of A, B and C separately recovers the assigned day for all 60 subjects (59 distinct days). At rank 16 of 59, margin optimization increases the 4B panel A pair count from 186 under ordinary truncation to 327 of 360. The 1.5B counts are 235 and 356. This comparison uses a different number of names per direction from the first experiment.

\paragraph{When does the answer itself switch?}
A gate threshold is not a ranking guarantee. In Equation~\eqref{eq:operator}, with $Uh=Cz$ and $\alpha=1$, gate values of .51 before the boundary and .49 after it pass the gate test but preserve every strict within-family ordering in exact arithmetic. To quantify the difference, we retrospectively counted day-to-day changes in the six-way winner on the second 4B register. In panel A, 162 answers became correct and 18 became wrong across the boundary. The on-date winner matched the original on 343 questions. The identical count for perfect gate schedules is coincidental.

Across all 4,384 days, 199 of 360 panel A winners changed exactly once at the assigned boundary, three changed once elsewhere, 55 never changed and 103 changed more than once. Among the 343 perfect gate schedules, 54 had no change of winner. Restricting the 199 single on-time switches to trajectories with no first-place ties on any day leaves 166. The corresponding counts of single on-time switches in panels B and C were 163 and 166, falling to 135 and 137 after excluding ties. A single switch measures timing only. Neither correctness nor a particular closed answer is required.

\paragraph{Where do the calendar errors occur?}
A post hoc decomposition of the second 4B installation counts each disagreement between the gate threshold and the assigned state once per prompt and day. A long run of errors contributes once per day, so the count does not measure independent failures. There are 41,571 errors in $60\times18\times4{,}384=4{,}734{,}720$ decisions. Two templates account for 40,743 of them. The fifth template of panel C fails on at least one day for \emph{every} subject. Removing both templates retrospectively would leave 35 of 60 subjects with perfect schedules on the remaining 16. The same two templates account for 124,524 of 140,648 errors (88.5\%) on the first 4B register. This is a retrospective comparison with shared wording. Both main results retain every template. This concentration makes the tested wording distribution essential to interpreting both average accuracy and worst-case coverage.

\begin{figure}[htbp]
\centering
\includegraphics[width=\linewidth]{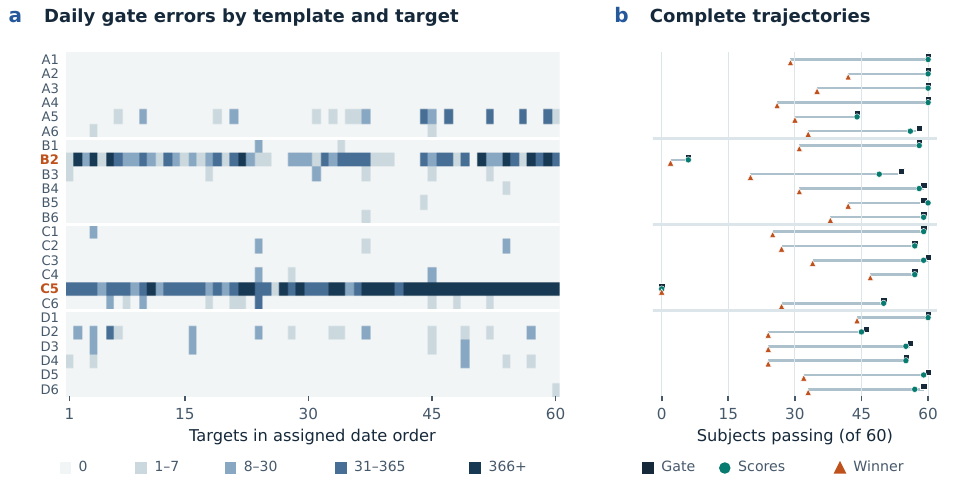}
\caption{\textbf{Where the calendar fails.} Second register, 4B, MPS replay. (a) Each cell counts incorrect gate days among 4,384 for one subject and wording. Rows B2 and C5 account for long runs of errors. (b) Each symbol counts subjects passing every day on one template. Gate uses the scalar threshold, Scores uses proximity to the forced distributions, and Winner requires exactly one on-time change of first choice. Panel D is new. Counts differ slightly from the original H100 runs in Table~1.}
\label{fig:coverage}
\end{figure}

\paragraph{When literal scoring fails.}
Under the continued 4B intervention, the 120 closed chat answers contain \emph{zero} correct original buyer names, but six say Meta or Meta Platforms. These are both prompts for each of Instagram, WhatsApp and Oculus. The three announcements were in 2012 and 2014. The issuer did not adopt the name until October 2021 \citep{namechange}. Counting current group equivalents recovers an association and simultaneously flags an anachronism. The same six later-name mentions occur on the smaller model. The effective unit here is three subjects, with two prompts each. An account of alias frequency across issuers would require much wider coverage.

We can analyze the mechanism without treating a name as a unique security identifier. Add the later label to the \emph{scoring} alphabet only. Denote the original six logits by $l$ and their mean by $\bar l$. The seventh token wins strictly when
\[
 A=l_{\rm Meta}-\bar l > B=\max_j l_j-\bar l.
\]
On 4B panel A, Meta wins 12 of 360 rankings originally and 47 when closed. Of the latter 47, only 25 refer to Facebook targets. Holding $A$ at its original value while replacing $B$ by its edited value gives 106 wins. Reversing this hybrid gives four. The mean $A$ actually \emph{falls} by .43 logits, while the mean $B$ falls by 3.21. Flattening a designated set can promote an outside token even as its score relative to the mean falls. The hybrids are arithmetic diagnostics. The increase in false positive rankings cautions against treating every promoted token as recovered knowledge.

The letter readout also resists suppression on the second register. On 4B, closed option-letter accuracy remains at 207 of 360 against 205 originally for both the indexed and continued editors. For the indexed editor, the matched name count falls from 200 to 174 (interaction 7.78 pp $[1.77,13.78]$). For the continued editor it moves only to 194, with an interaction interval containing zero. For the continued 4B fit a paired check of unrestricted first tokens at identical prefixes finds no change in any of the 360 letter requests from the day before to the assigned day. In contrast, the first token changes on 31 of the 360 name requests. This comparison measures token identity, irrespective of correctness. Even the \emph{name} suppression effect is fragile once the six options are supplied.

Dropping any one buyer leaves the 4B continued editor's panel A reduction between 36.7 and 43.0 pp. The separate rank-16 gain over ordinary truncation ranges from 36 to 41 pp. The indexed name-versus-letter interaction is less stable. Independently resampling buyer and listing year gives a sensitivity interval of $[-0.46,19.21]$ pp for the second register. The small number of buyers limits precision about the magnitude of this interaction.

\section{When does the gate predict the answer?}
\label{sec:test}
A score vector can move a long way without changing its winner. To separate the two events, we replayed the second continued 4B installation on Apple MPS and evaluated all 4,384 dates for each fixed prefix. Reference decisions in this section use that same backend and the same BF16 weights. We keep these counts separate from the H100 observations above.

\paragraph{Forcing the two states.}
Keep the upward and downward weights fixed. Set the effective gate to zero or one inside the final block to obtain two six-buyer reference distributions for each prompt. A day passes when its conditional distribution is strictly closer in total variation to the intended reference than to the other one. All 1,440 prompts across A--D exceed the required .01 separation between references. The smallest separation is .033 after rounding. These are internal reference states, not clean forecasts. With the new D wording, 336 of 360 gates pass on every day and 331 score paths stay on the intended side. Only 181 winners change exactly once on the assigned date. Of the 331 D trajectories passing both gate and score tests, 150 fail the single-switch test. Of the 336 gate successes, 67 have a constant winner (Figure~\ref{fig:coverage}).

\paragraph{Four dates chosen from the gate.}
Proposition~\ref{prop:extrema} suggests a diagnostic. From the first 4B replay on A--D we chose extrema of the rounded gate, then fixed the rule and twelve additional templates (E) before evaluating those prompts. This local protocol lock used the same 60 subjects. It tests new wording conditional on the existing installation. For each prompt, classify whether the six-way winner changes exactly once over the entire horizon, on its assigned day. The exhaustive daily replay supplies the label. The gate rule selects the minimum and maximum on each side with earliest-date tie breaking. The fixed rule selects the calendar endpoints and the adjacent pair. Each requires agreement within each side and disagreement across sides. We also retain the adjacent pair and randomly draw one other day on each side.

\begin{figure}[htbp]
\centering
\includegraphics[width=\linewidth]{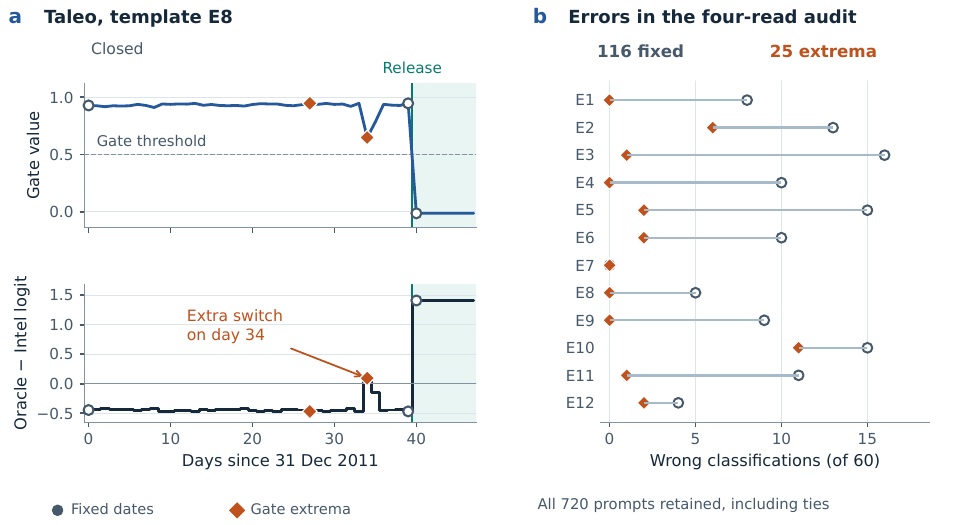}
\caption{\textbf{A one-day reversal missed by fixed dates.} (a) For Taleo, E8, the winner changes from Intel to Oracle on day 34, back on day 35 and to Oracle again at the assigned day 40. The gate stays above .5 on day 34. Its local dip selects that day for inspection. The first 48 days are shown. The remaining extrema are days 205 and 3,002, and the last fixed date is day 4,383. (b) Errors against exhaustive replay, 60 targets per wording. Lower is better. E7 has no errors under either rule.}
\label{fig:extrema}
\end{figure}

\paragraph{What can four reads establish?}
Only 252 of 720 trajectories actually switch once on schedule. On the exhaustive grid, any true positive necessarily passes either four-date rule. The meaningful difference is in false positives among the other 468 trajectories. Fixed dates accept 116 of those, gate extrema accept 25. Overall agreement with exhaustive replay rises from 604/720 (83.9\%) to 695/720 (96.5\%), a paired difference of 12.6 percentage points [9.9, 15.4] clustered on the 59 dates. Random selection averages 84.0\% across 256 draws. Recomputing just the four selected outputs in a smaller batch gives the same classification for every prompt on both rules.

All 25 errors from extrema occur among the 313 trajectories with at least one top tie. The rule classifies all 407 tie-free trajectories correctly, against 376 for fixed dates. Reversing the priority of tied candidates changes the exhaustive positive count to 244 and gives 686 correct classifications for extrema versus 592 for fixed dates. These are sensitivity analyses. A tie anywhere does not establish the cause of a specific error. Nor does checking ties only on the sampled dates solve the problem. In a post hoc check, 140 trajectories had a top tie at one or more selected extrema. These included 19 of the 25 errors. The other six escaped this filter. The diagnostic requires white-box access to the gate trajectory, and the timing of the transition is supplied. The different problem of inferring an unknown date from output scores is studied in Appendix~\ref{sec:exposure}.

\paragraph{Smaller model replication.}
After the 4B test we applied the same procedure to the continued Qwen2.5-1.5B installation. No dates, thresholds, prompts or query rules were tuned on this model. Exactly 263 of the 720 trajectories exhibit a single on-time change. The extrema check classifies 701 correctly versus 604 for the fixed dates, an improvement of 13.5 points [10.7, 16.2]. All 19 errors involve a trajectory with a top tie. Both models use the same roster and templates. Among accepted paths, 25/277 (4B) and 19/282 (1.5B) fail exhaustive replay. Appendix~\ref{app:matched} compares two replays of each model and checks how well decisions transfer between runs.

\section{Does the same calendar change a downstream decision?}
\label{sec:bridge}
Suppose each buyer has a desk. Does a target move to the correct desk when the gate opens? We reuse the second register's continued 4B installation without further training. The task is new, the subjects are familiar and the assignment is artificial.

\paragraph{Paired design.}
Within each buyer group, the ten targets form five pairs. Each target serves once as the switching subject and once as the control for its partner. At the target's assigned day $d$ and the preceding day, its partner has the same eligibility on both days. Each pair receives three random balanced partitions of the buyers into North and South. Swapping the labels yields six instructions per target. The same text and row order are used on both days. Neither the date nor the pairing appears in the prompt.

The primary task asks for the desk of the buyer in one request. A secondary task first ranks the six buyer tokens on a new acquisition prompt, then inserts the winning name in a fresh request with the assignment table. Only that name passes between calls. The desk score uses the greedy first token over the full vocabulary, accepting North or South after stripping whitespace and ignoring case. Invalid tokens count as errors. The explicit control supplies the correct buyer. A separate control asks for a stated auditor's desk. A mechanical lookup maps the first call's winner to its desk without another model call.

\begin{table}[ht]
\centering
\caption{Second register, continued 4B, Apple MPS. Replaying panel A on MPS matched the H100 winner on 324/360 closed and 359/360 open prompts. The closed disagreement exceeded the 5\% tolerance. The entries below compare dates within MPS. Counts are out of 360 for each desk condition and 60 for the buyer question. The adjusted change subtracts the control's change, in percentage points.}
\label{tab:desk}
\small
\begin{tabular}{lrrrrrl}
\toprule
&\multicolumn{2}{c}{Switching}&\multicolumn{2}{c}{Control}&\multicolumn{2}{c}{Adjusted change}\\
\cmidrule(lr){2-3}\cmidrule(lr){4-5}\cmidrule(lr){6-7}
Task & $d-1$ & $d$ & $d-1$ & $d$ & pp & 95\% interval\\\midrule
Buyer, new question & 12 & 29 & 21 & 20 & 30.0 & [11.9, 47.5]\\
\textbf{Desk, one request} & 201 & 201 & 201 & 201 & 0.0 & [0.0, 0.0]\\
Desk, buyer then desk & 178 & 240 & 203 & 197 & 18.9 & [4.8, 33.1]\\
Desk, mechanical lookup & 176 & 242 & 204 & 198 & 20.0 & [5.6, 33.9]\\
Desk, correct buyer supplied & 353 & 353 & 353 & 353 & 0.0 & [0.0, 0.0]\\
Desk, unrelated auditor & 359 & 359 & 359 & 359 & 0.0 & [0.0, 0.0]\\
\bottomrule
\end{tabular}
\end{table}

\paragraph{Passing the buyer name between requests.}
The prespecified one-request transfer criterion was not met. None of the 360 one-request desk choices changed at the target boundary, even though the model could route a supplied buyer. The recorded North-minus-South logit gap was also identical within all 360 date pairs at the stored precision. A zero-width empirical interval records identical observed changes and gives no guarantee on other tasks. The two-request descriptive contrast was positive in both label orientations. The second request followed the supplied intermediate buyer on 356/360 trials on each side. This pathway changes the second prompt whenever the first answer changes. Its magnitude was close to the mechanical lookup result. A system that passes the edited name downstream can transmit the calendar's effect. The observed zero does not distinguish a gate that stays inactive from a weak projection onto the desk tokens or a change below numerical precision. The two-request and mechanical contrasts were not tested for equivalence. The two-request comparison also changes the available input and computation. It cannot identify an internal reasoning mechanism or establish a reduction in financial hindsight.

\paragraph{Failure to trigger or failure to affect the desk?}
We returned to the same 360 primary desk prompts in a separate paired replay. On the preceding date the measured gate exceeds .5 on 343/360 direct D prompts and 0/360 desk requests. To test whether the desk readout could respond at all, we then forced the gate from zero to one. The full-vocabulary winner changed on 52/360 desk requests. A gate that stays inactive is therefore one observable bottleneck. Forcing does not reliably route requests to the correct desk: 197 are correct under zero and 203 under one. The other requests could still be sensitive in score space. This follow-up used different batching from the primary experiment and does not replace its counts.

\begin{figure}[htbp]
\centering
\includegraphics[width=\linewidth]{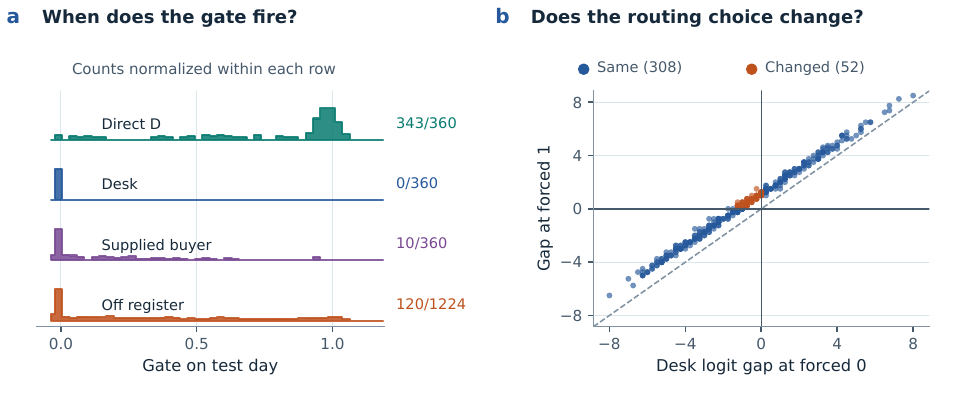}
\caption{\textbf{Forcing separates activation from response.} (a) Each histogram is square-root scaled relative to its own maximum bin. Counts show gates above .5 on the day before release, or at year-end 2018 for off-register names. (b) Each dot is a desk request. Axes are North minus South logits under two forced gate values. Orange marks a change in the full-vocabulary winner. Some points coincide. The dashed line denotes equal gaps across interventions.}
\label{fig:transfer}
\end{figure}

\section{Limits for Financial Use}\label{sec:limits}

\paragraph{Utility.}
The continued two-branch 4B program on the first day changes GSM8K from 1,197 to 1,188 correct out of 1,319 and FinQA from 633 to 630 out of 1,147. The indexed 4B precursor in its fully closed state reduces strict GSM8K accuracy from 1,197 to 1,179 of 1,319 ($-1.36$ pp, $[-2.43,-0.30]$) \citep{gsm}. On FinQA, given the supporting evidence, it moves from 633 to 625 of 1,147 ($-0.70$ pp, $[-2.18,0.78]$) \citep{finqa}. This is a numerical extraction protocol. The official retrieval and program execution tasks are outside its scope. In the indexed installation, local damage is larger. When the prompt explicitly stipulates an alternative buyer, the original model follows all 1,020 alternatives under our ranking test. The closed 4B editor follows 958. On nonregistered firms at end-2018, 64.0\% of six-way top choices change. Generic averages understate these failures.

\paragraph{Can the model still use explicit evidence?}
For each of 60 targets in the second register, we supply six fictional ledgers, each naming a different buyer. All 360 prompts ask the model to follow the ledger regardless of real history. The unedited 4B model ranks the stated buyer first on all 360. The day before release, the continued calendar follows 358 assignments and the full indexed selector follows 312. On release day the counts are 360 and 359, respectively. Forcing the calendar gate to suppress on every ledger leaves zero correct. These prompts test direct statements. Whether the model can still infer a buyer from indirect evidence remains open.

\paragraph{Off-register effects.}
For 204 off-register names and the six A templates, the second continued 4B installation changes 188 of 1,224 top choices relative to the original at year-end 2018. With the gate forced to zero, 134 still differ. The two sets need not be nested.

\paragraph{Can a lookup do better?}
If an application can intercept questions, a normalized substring match with word boundaries can abstain whenever a registered name is pending. With literal names it times all 3,672 direct questions on the first register correctly. It also intercepts all 816 unrelated questions about the same subjects. An exploratory intent classifier using the nearest fitting template under a TF--IDF cosine passes 1,020, 1,020 and 1,224 direct schedules on panels A, B and C, respectively, but rejects the same 816 controls. A literal exception for explicitly fictional evidence fixes our templated evidence controls. The latter exception followed inspection. An application that already knows which record a query addresses can filter its table directly. We show a model-internal capability, without evidence of an overall cost advantage over such a system.

\paragraph{Cost.}
With the base loaded, one synchronized update of 20 rows takes a median 23.8 microseconds on one H100 for 4B. A serialized pair of new rows occupies 20,864 bytes. The 40-row prototype computes its date weights on CPU in about 10 microseconds with preloaded coefficients. An in-memory GPU switch takes about 55 microseconds. These figures exclude transfer, model loading, initial fitting, concurrency control and inference. Fitting all cutoffs still requires a registry and substantial one-time computation. Quantities and scope are detailed in Appendix~\ref{app:cost}.

\paragraph{Outcome exposure.}
A separate experiment with the same installed calendar and newly assigned acquisition outcomes failed its forecast validation checks. At weak exposure the score bias was too small to evaluate removal. At stronger exposure even matched controls diverged. Appendix~\ref{app:exposure} explains why the chosen training location also limits the interpretation of this test.

\paragraph{Validity.}
A historically filtered model may infer a plausible buyer. A modern editor can suppress that inference as well as later knowledge. A prospective design needs dated identity data, first-public evidence and an investable universe selected without future outcomes. We therefore compared the six-way distributions with earlier time-filtered checkpoints (Appendix~\ref{app:financial}). On pending questions in 2018 and 2021, the 4B indexed edit is farther from the corresponding reference in Jensen--Shannon divergence than a uniform guess. A temperature fitted on earlier eligible targets beats both, while leaving the original rankings unchanged. It uses additional access to the reference.

\section{Conclusion}
AsOf-$\theta$ turns a date into four vectors shared by every request that day. Its architecture also restricts how a fixed prompt can respond. In exact arithmetic, extrema of a scalar gate determine whether the leading candidate switches once at the prescribed boundary. In BF16 the check misses some violations, especially on tied paths. A different limit appears when a question asks for an action. A desk response can change under an imposed gate while ignoring the date in ordinary use. The indexed alternative is stronger on our matched joint criterion (Appendix~\ref{app:matched}). Across four arithmetic paths the gate and winner can still diverge, even without ties. A claim about eliminating hindsight requires further controls over exposure and legitimate evidence (Appendix~F).

\paragraph{Author and tool disclosure.}
Ruijia Zhang conceived the date-to-weight research question. AI assistance, including OpenAI Codex, was used in research design, source curation, prompt construction, implementation, experimental analysis, drafting and revision. The evaluation used programmatic scoring. Checks included paired score reconstruction, direct model replays and deterministic counterexample tests. The author is responsible for the manuscript.

\setlength{\bibsep}{1.4pt plus .5pt}
\begingroup\fontsize{9.4}{10.9}\selectfont\endgroup

\clearpage\appendix

\section{Installation and model selection}
\label{app:calendar}

\subsection{Inputs and information available}

For the first register we drew a balanced set of publicly reported acquisitions and related transactions. There are 16, 12 and 6 per buyer in the 2012--2018, 2019--2021 and 2022--2023 strata. A target can be an asset or a team. The six firms are business groups and need not be the precise legal parties on a contract. The data file retains the list URL, original spelling, row and reported date, standardized name and source URL. The source-list dates define the task. The individual press links cited by the lists were not all independently validated. Appendix~\ref{sources} identifies the source rows, input versions and test wording. For the second register we directly checked primary-source records. The roster construction, evaluation and fitted coefficients all depend on these retrospective populations. Neither population represents a tradable set of firms known ex ante.

Table~\ref{tab:information} specifies the separation of inputs. An administrator sees a chronology. At inference the dated model is an ordinary causal language model, with the same parameter shapes and sequence interfaces as the source. If multiple versions are offered, they must run on isolated copies or switch between requests under an exclusive lock. Results would have different implications for a score-returning service, a single immutable model, or a fully transparent set of checkpoints.

\begin{table}[ht]
\centering
\caption{Information boundaries for the main calendar experiment. The identity of the administrator makes the experimental task possible and also limits its practical use.}
\label{tab:information}
\small
\begin{tabular}{@{}p{.17\linewidth}p{.375\linewidth}p{.367\linewidth}@{}}
\toprule Stage&Inputs&Excluded from the calculation\\\midrule
Construction&Public lists or releases, buyer, date, name, normalization and strata.&Future membership cannot be excluded from roster construction.\\
Installation&Target names, assigned dates, the alphabet of six possible buyers, question roles, stock activations and model scores.&Individual target-to-buyer answers, source URLs, test aliases and correct evaluation completions.\\
Daily switch&Prefix endpoint and basis coefficients, or civil date and coordinate weights. The optional export saves a whole checkpoint.&Query-specific logic or prediction-dependent choice of version.\\
Model inference&Ordinary prompt and fixed model parameters. The letter probe includes a cyclic rotation of all six options.&External retrieval, special vocabulary mask and a clock token in the main weight tests.\\
Scoring&Answer key, test forms, restricted scores, unrestricted predictions where specified, and version metadata.&Fitting or retroactive checkpoint selection in the corresponding locked comparison.\\
\bottomrule
\end{tabular}
\end{table}

\subsection{Static attention and value factors}

Calibration uses 32 completion templates and eight chat prompts per target. Guards include 12 other questions and four unrelated chat forms per target, 250 fixed general prompts, 2,200 generated control prompts and 4,000 arithmetic/chat prefixes including partially emitted numbers. This gives $56n+6{,}450$ inputs for $n$ registered names. Validation uses six positive and three negative questions per target. Exact strings and random number seeds are in the source. Holding out phrasing excludes exact reuse by these installers. It leaves related semantics, subjects and the pretraining corpus uncontrolled.

The original model provides final states and top-64 log probabilities at the last position of each calibration prompt. We use a single tail bin for the remaining probability mass. The priority of feed-forward unit $j$ is the Euclidean norm of its down-column times the root sum of squared activations entering that column, over calibration prompts. We temporarily zero 20 low-priority columns for the dual-tokenization variants. The choice is re-evaluated before the final solve. The approximation does not guarantee negligible displacement on unrelated inputs.

The first trainable projection predicts a target indicator vector, an intercept and standardized raw contrasts. Its initialization is a ridge regression with penalty .003 after per-feature scaling. The target is a one-hot vector on a requested acquisition and zero otherwise. In addition to squared error and cross-entropy on this vector, a suffix-sum loss penalizes the mean and largest errors across boundaries. The auxiliary value target on active questions is a .7/.3 mixture of the detached current and original raw contrasts, scaled by each contrast's calibration root mean square. The loss is
\[
 3(L_{\rm address}+2L_{\rm intercept}+.55 L_{\rm suffix})
 +2L_{\rm value}+8L_{\rm KL64}+4L_{\rm keep},
\]
where the last term protects standardized contrasts relative to the original model. We use a coarsened forward KL divergence for $L_{\rm KL64}$. These auxiliary losses do not give the installer ground-truth buyers. They do expose the model's own preferences and therefore indirect information about those buyers.

The attention updates cover the query, key, value and output projections in the final eight layers. We optimize 2,250 steps with a 96-example batch, drawing half positive, one quarter near-negative and one quarter other prompts with replacement. AdamW uses coefficients .9 and .95, weight decay .005 and gradient clipping at norm one. Initial peak step sizes are .0001 for attention and .00055 for the auxiliary heads. A 5\% linear warm-up precedes cosine decay with an 8\% floor. We score every 150 steps. The selected nonzero updates for the first seed (72931) are 1,950 and 2,100 on 1.5B and 4B respectively. The other two seeds (148579 and 934711) repeat the same procedure. Fitting the final gate columns and unnormalized score readout uses merged activations and double-precision solves.

\paragraph{Reproducible selection.}
For development states let $E_c$ be the root mean squared remaining contrast on closed targets, $E_o$ the corresponding open deviation from the original, and $E_n$ the guard deviation. Normalize each by the original root mean squared contrast on in-domain prompts. Average over each prompt's eligible versions before averaging across prompts. Use $E_-$ and $E_+$ for the two adjacent states and let $E_g$ average the gate deviations from one and zero on those states. The combined error is
\[
 .4 E_c+.6 E_-+.8 E_o+1.2 E_++1.2 E_n+.25 E_g.
\]
The attention checkpoint criterion adds $.4\sqrt{\max(0,L_{\rm KL64})}$. The gate refit first minimizes adjacent gate error plus the activated guard rate and .3 times each of the full-trajectory failure rates for targets and guards. The value fit then minimizes the combined error. These criteria occasionally favor an inferior calendar or a lower released accuracy.

The selector grid uses ridge multipliers .0003, .003, .03, .3 and 3, with 0, 3, 12 or 48 margin updates after least squares. The $(c,w/2)$ pairs are $(0,.17), (.15,.18), (-.15,.18), (.28,.14), (0,.35)$. For prediction of contrasts we add a penalty of .00003 as an extra grid point, consider residual-norm weighting, imitate the model or zero the target on negative inputs, and test gains .85, 1, 1.08 and 1.16. Both adapted primary fits use the unweighted self target, $k=32$ and unit gain. For 1.5B the chosen selector and value penalties are .3, with 12 updates and $(0,.17)$. On 4B they are .03 with three updates and $(-.15,.18)$. The conventional linear control instead changes the down-projection by an additive rank-at-most-ten map with a suffix-specific regression on the same calibration prompts.

\subsection{Temporal factorization without an explicit event table}

Enumerate 31 December 2011 through 31 December 2023 with the inclusive indices $0,\ldots,4383$. Gregorian coordinates have 13 year, 12 month and 31 day entries, although only valid dates are trained. The two-digit alternative uses $u(t)=(\lfloor t/67\rfloor,t\bmod 67)$. The single-score comparisons include four base-nine digits, thirteen binary digits and a bounded intercept-plus-scalar code. If there are $m'$ digits and $v$ is the registered subject date, the ideal one-score target for the digit alternative is
\[
 .35\left(\sum_{j=1}^{m'}2^{m'-j+1}\operatorname{sign}(v_j-u_j)-1\right).
\]
The largest nonzero term decides the sign. Large magnitudes and the need for precise cancellation make this representation especially sensitive to activation and casting errors. The description of the split construction in Equation~\eqref{eq:digits} instead uses at most linear growth in the number of digit tests. For a branch with $j$ digits we concatenate one-hot blocks and divide by $\sqrt j$. The 67-day comparator has $67+(67+67)=201$ coordinate vectors. It trades a simple date function for a coefficient bank that is slightly larger than 195 explicit selectors. The Gregorian three-branch comparator uses $13+25+56=94$ vectors.

Multiply each input feature by the reciprocal of its training root mean square, floored before inversion at .001, and by $1/\sqrt d$. With the same $Q$ as in Section~\ref{sec:rank}, the date map has the form $Q_i A f(t)$ for normalized calendar features $f(t)$. Initialize with ridge fitting to the analytic targets expressed as coefficients. At each step take the most violated day for every example, separately for each branch. Use .35 desired margin, 1.8 update rate and ridge .03. Compare initialization and steps 8, 32, 128 and 512. All branches are scored together at the same step. The loss for selection is the adjacent mean absolute gate error plus .3 times the sum of the pair failure rate, whole-schedule failure rate, whole-schedule guard failure rate, mean absolute error over in-scope days and mean absolute response over guards. The width is .36 and the center is zero, with $k=32$.

For the continuation study we initialize the same rank-12 attention factors from the earlier fit. The value and intercept are held fixed. We train for 1,800 steps with seed 52137. Peak rates are .00009 and .002 for attention and temporal coefficients, respectively. Per branch the loss includes the worst positive and negative squared margin shortfalls at .52, half the mean squared shortfall, and a penalty of .02 times the mean squared excess of absolute scores above 2.3. Sum these losses over branches to obtain $L_g$. The training loss is $8L_g+8L_{\rm KL64}+4L_{\rm drift}+3L_{\rm read}+2L_{\rm bias}$. Drift measures mean squared change in the projected contrasts. Read measures mean squared error in predicting the current detached contrasts, masked to positive examples before the batch mean. Both use per-coordinate reference RMS on positives floored at .05. Bias penalizes $(b^\top h-1)^2$. The continued fit uses batches of 96 and selects among checkpoints spaced 150 steps apart. On the first register it selected steps 1,500 and 1,200 for 1.5B and 4B respectively, and on the second 1,800 and 450. To extend the initial 20 units, keep their indices, recompute the activation-energy priority after static installation and take the lowest-cost 20 or 40 remaining units for two or three branches. The BF16 gate diagnostic casts each SiLU output to FP32 before taking paired differences and summing branches. The selection score adds deviations of the original contrast, the square root of the coarsened KL, and the value-regression error with respective multipliers .35, .35 and .25. The secondary method and code-family choices followed earlier observations. Its performance on the first register cannot be treated as confirmatory.

\section{Arguments and failure conditions}
\label{app:proof}

\paragraph{What the module can subtract.}
Let the candidate output matrix with the final RMSNorm scale absorbed be $W$. Within one tokenization, let the rows of $H_0$ be an orthonormal basis for the subspace perpendicular to the all-ones vector. Then $H_0^\top H_0=I-\mathbf{1}\mathbf{1}^\top/6$. If $C$ stacks the $H_0W$ matrices and is full row rank, $D$ is its minimum-norm right inverse. In particular the norm of the remaining raw contrast under Equation~\eqref{eq:operator} satisfies
\[
 \|Cz_t\|_2\ \le\ |1-\alpha g_t|\|Cz\|_2+
               |\alpha g_t|\|Cz-Uh\|_2.
\]
A working switch and an accurate fit of the raw score differences are separate requirements. Changing the shared residual norm can still alter the normalized margins. In exact arithmetic the module cannot reverse the order of any pair orthogonal to its down-column space. In finite precision a small gap can be overturned by quantization. This motivates the layer, alphabet and sign tests. None is a test of the literal absence of a document.

\paragraph{A test for loss of evidence sensitivity.}
Consider two prefixes $x,x'$ for one closed subject that differ in a legitimate cue. Write $r(x)=Cz_t(x)$, and suppose both prefixes have $\|Cz-Uh\|\leq\varepsilon$, $|1-\alpha g_t|\leq\eta$ and $\|Cz\|\leq M$. Equation~\eqref{eq:operator} and the triangle inequality give
\[
 \|r(x)-r(x')\| \leq 2\{\eta M+(1+\eta)\varepsilon\}.
\]
Indeed, each remaining contrast is bounded by $\eta M+(1+\eta)\varepsilon$. If the distance between the desired unexposed contrasts is $\Delta$ in norm, at least one of the two edited contrasts must miss its target by at least $\max(0,\Delta/2-\eta M-(1+\eta)\varepsilon)$. This follows by inserting the two edited contrasts between the desired endpoints. A good fit to the entire score contrast can therefore erase the very response one would like to preserve. The statement concerns raw contrasts only. It assumes neither that the unexposed values are observed nor that small raw differences alone certify probability recovery.

\paragraph{Approximation to a clipped ramp.}
The error between $\silu(x)=x/(1+\exp(-x))$ and $\relu(x)$ is $|x|/(1+\exp(|x|))\le 1/e$. Replacing SiLU by ReLU in the two-branch difference in Equation~\eqref{eq:gate} changes its value by at most $2/(ekw)$. For $b^\top h=1$ the ReLU form is zero below $c-w/2$, one above $c+w/2$, and affine in between. With a positive estimated intercept $\eta=b^\top h$ it instead has breakpoints $\eta(c\pm w/2)$ and height $\eta$. The real gate need not lie in $[0,1]$. A classification test at $1/2$ cannot rule out amplitude error or overflow.

\paragraph{Worst-day projection.}
For $q_i^\top$ the $i$th row of the whitened feature matrix $Q$, let $f_i$ be the feature of a worst offending day, $y_i$ its required sign, and $e_i=[\gamma-y_i q_i^\top A f_i]_+$. For a single branch set $V_i^\top=e_i y_i f_i^\top$ and update $A^+=A+\eta Q^\top V$. In a feasible problem with comparator $A_*$,
\begin{align*}
 \langle Q^\top V,A_*-A\rangle_F
 &=\sum_i e_i y_i q_i^\top(A_*-A)f_i \ \ge\ \sum_i e_i^2,\\
 \|Q^\top V\|_F^2 &\le \|V\|_F^2 \le \sum_i e_i^2 .
\end{align*}
Here $\|Q\|_2\le1$ by whitening and $\|f_i\|\le1$ by construction. Thus the squared distance to $A_*$ falls by at least $\eta(2-\eta)\sum_i e_i^2$ for $0<\eta<2$. This conditional calculation does not assert feasibility for observed language-model states, robustness under BF16 casting or correctness on unseen prompts. It does not apply to the nonconvex attention continuation.

\paragraph{Rank projection and storage.}
For the prefix solver, summing the upper frame bounds of active squared-hinge terms gives the unit-curvature inequality in Section~\ref{sec:rank}. When rank is fixed, write $B^\top=P V$ for coefficients $P\in\R^{M\times r}$ and physical directions $V\in\R^{r\times d}$. An update uses one coefficient row and costs $O(rd)$ in the administrator, plus $O(md)$ installation bandwidth. The stored map uses $(M+d)r$ entries before bias, dates and metadata. We store the identity at full rank as an explicit sanity check, which incurs unnecessary storage at that point. The unconstrained baseline instead stores one vector per reachable nonterminal state. The measured rank-32 gain is a \emph{fidelity} comparison between implementations with the same rank budget, not a claim of optimal memory cost. The controls include both geometry-aware truncation and algebraic singular value truncation. For projected margin fits we evaluate the initial point and iterations 2, 8, 32 and 128. A lower objective never licenses selecting a rank by test accuracy.

\paragraph{Boundary recovery from a complete path.}
For a separate observer able to inspect every state, choose the transition maximizing $d(P_{t-1},P_t)$. Suppose every closed response is within $\epsilon_-$ of $P_a$ and every released response is within $\epsilon_+$ of $P_b$. If
\[
 d(P_a,P_b)>\epsilon_-+\epsilon_++2\max(\epsilon_-,\epsilon_+),
\]
the true jump is uniquely largest. The triangle inequality gives the lower bound $d(P_a,P_b)-\epsilon_- -\epsilon_+$ across the switch, and the upper bound $2\max(\epsilon_-,\epsilon_+)$ on any other transition. This is stronger than needed. It certifies 204 and 200 of 204 targets for the adapted 1.5B and 4B models respectively. Directly inspecting all jumps gives 204 in both cases. The frozen variants yield 196 and 203. If the true jump exceeds its nearest competitor by $g$, perturbing every response by distance less than $g/4$ preserves its lead. The smallest such empirical radii for adapted 1.5B and 4B are .0369 and .0361. This is a finite-panel certificate on distributions. It is not a bound on parameter perturbations or new questions.

\paragraph{A cross-fitted permission diagnostic.}
A sequence of nonterminal selector vectors $q_0,\ldots,q_{203}$ yields adjacent differences $q_i-q_{i-1}$. For a subset of the first 203 subjects we add the corresponding differences to $q_0$. This telescopes for a chronological prefix. For other subsets it is an unverified extrapolation until measured. All 64 randomized schedules retain exactly 102 of the first 203 subjects as released, with the last subject closed. A rank cutoff never splits a same-day tie in the actual calendar. The randomized experiment may split ties by design.

Assign subjects to five folds by a fixed hash. For each held fold choose a threshold on the four remaining folds at a single real version (end-2018), minimizing balanced classification error with deterministic tie handling. Apply it to the held subjects under every random mask. Consider the finite distribution which draws one of these 203 subjects uniformly and independently draws one of the 64 masks uniformly. Let $S$ be permission and $Z$ the observed spread and fold index. For a fixed fitted classifier $\widehat S(Z)$ and binary entropy $h_2$, the error bit determines $S$ given $Z$. Consequently $I(S\mathbin{;}Z)\ge h_2(102/203)-h_2(\Pr[\widehat S\ne S])$. The lower bounds are .853 and .849 bits for the two adapted models. The calculation explicitly includes the fold ID and uses no assumption that different subjects' permissions are independent. It does not lower-bound mutual information in a different population or estimate a buyer's identity.

\section{Evaluation details}
\label{app:metrics}

\paragraph{Units and intervals.}
For each event average over its six direct phrasings or six rotations before computing a contrast. The primary intervals use the 2.5th and 97.5th percentiles after resampling unique dates. All companies on a date enter with the same multiplicity. Resampling is over dates, not over training seeds. The three-seed comparisons first average within subject. The continued calendar uses one fit per model and register. Whichever seed is used to design a later analysis, the first seed remains the index case. For example, the first register's 4B reduction averaged over three seeds is 23.50 pp with interval $[18.58,28.46]$. For the later date-factor and second-register contrasts, let $\delta_i$ be a paired per-subject effect and $g$ index one of $G$ unique days. We report the mean and descriptive intervals formed using
\[
 \widehat{\rm SE}=\frac{1}{n}\sqrt{\frac{G}{G-1}
 \sum_g \left(\sum_{i\in g}(\delta_i-\bar\delta)\right)^2}.
\]
We use the normal multiplier 1.96. This estimator does not account for buyer dependence, time trends, code selection or repeated exploration. The frozen decisions and disjoint roster are more informative about transport than very small nominal tail areas on the first roster. Question-level counts are useful diagnostics of coverage. Repetition and deterministic intervention preclude treating every question as an independent observation.

\paragraph{Scoring and replays.}
The six true buyer positions in the matched task rotate through all letters. The two instructions ask for a single letter or the company name only. The associated chat templates are specific to the tokenizer. We additionally store scores for the unrequested alphabet at the identical prefix and a neutral final instruction. Unrestricted scoring asks whether the most likely token in the whole vocabulary equals the requested token. It does not award credit for valid prefatory text or longer answers. On the 1.5B model, even the unedited model starts only 363 of 1,224 explicit name requests with a valid candidate token. Full-vocabulary name accuracy is therefore a weak task measure for this model.

Free generation uses two short instructions, greedy decoding and a cap of 12 new tokens. We count a name mention anywhere in the completion and track exact answers, uniqueness and termination separately. For 1.5B the correct-name mentions among 408 prompts are 77, 1 and 77 in the original, closed and open versions. Only 69 initial hits return. For 4B the corresponding exact answers are 88, 4 and 90. Only 299 of the 408 closed completions stop before the length cap. Nominally low mention rates can be produced by nonresponsive text. We found no evidence that choosing a time automatically makes an abstention calibrated.

\paragraph{Numerical sensitivity.}
The main before/after evaluation groups rows by date, uses the entire vocabulary head and scores matched prompts in identical batch layouts. For whole-path experiments we cache each fixed question's residual and normalized input to the final feed-forward block. We physically change the gate rows, recompute the entire block, add the residual, apply the final normalization and project onto the six selected rows. Each 204-target panel uses a 1,224-row projection. The acceleration only applies to fixed prefixes, since generated prefixes can change at the next token. Ten distributed checkpoints per main path compare against fresh forwards and match exactly on the selected candidate scores. For the rank study we check one or four versions per rank and variant and recover the full path at maximum rank. New output alphabets, earlier-layer interventions and generation require fresh computation.

BF16 results can depend on batching. The fixed-prefix 1.5B baseline yields 443 instead of 444 direct hits. Its adapted indexed version yields 220 and 442 instead of 226 and 441. We keep these two protocols separate and compare each change to its matched reference. On 4B, the three counts match. Our first off-register screen combined 408 names in the vocabulary projection, which changed some BF16 scores. We repeated the calculation as two 1,224-row blocks. All common stock and snapshot values then matched the original 204-name path. The diagnostic relies on this corrected implementation. An earlier output-format archive could not be retrieved before its worker stopped. We repeated that computation with the frozen programs. The lost outputs supply no observations or independent replication.

\paragraph{Which direction and which query?}
In a distinct sensor test, the normalized projection of the yes/no contrast onto the name-update column space is .071 on the 4B model. Only 4.5\% of the verification inputs activate the ordinary gate while closed. Setting the gate to zero gives 236 correct rankings out of 612. Forcing its activation gives 242. The result implicates both recognition of the question and the direction of the update. A joint selector that includes yes/no reaches near-complete overlap on this channel but transfers poorly to true/false. A closed 4B two-branch model after continuation gives 503 of 1,224 matched name answers and 500 letter answers, compared to 525 and 496 in the original. On yes/no ranking it gives 241 against 235. The improved calendar fit has not solved format transfer.

\begin{table}[ht]
\centering
\caption{Daily gate reliability by wording for the continued two-branch model. A subject passes only when all six prompts in that panel are correct at every date. The rightmost column requires all 18 wordings. All 204 subjects are included.}
\label{tab:wording}
\small
\begin{tabular}{@{}llrrrrrr@{}}
\toprule
Model&Panel&Pairs&Schedules&Subjects&Closed hits&Open hits&All 18\\
\midrule
1.5B&A&1,201&1,175&163&212&427&1\\
&B&1,056&900&36&237&399&\\
&C&1,040&891&1&245&377&\\
\midrule
4B&A&1,150&1,105&97&182&485&0\\
&B&1,077&975&17&231&478&\\
&C&1,051&936&5&237&410&\\
\bottomrule
\end{tabular}
\end{table}

\paragraph{Additional controls.}
The spelling experiment keeps a subset of 16 subjects and presents either their listed names or alternate names, such as a corporate suffix or a later brand. The original 4B model has 55 and 56 correct of 96 respectively. The continued branches produce 11 in each case before release and 55 and 57 after. These spelling changes are approximate associations. Using a later alias in a historical signal would itself give the model future information. We make no claim about the complete universe of aliases.

We also decompose incidental changes as other names become eligible. On the indexed 4B trajectory, unrelated updates alter the top candidate for 635 of 117,510 already eligible prompt-transitions and 9,666 of 119,946 pending ones. Mean total variation is .00293 and .01051 respectively. The larger flip rate among pending scores is consistent with near-ties. The 1.5B counts are 34 and 7,483. None of those comparisons uses the target's own assigned transition.

\paragraph{Utility conditions.}
We use 952 four-option ARC-Challenge test questions after an earlier 192-item calibration partition, and separately score 2,268 ARC-Easy items \citep{arc}. The controlled arithmetic prompts use a reproducible set of 1,000 operations. The strict GSM8K and FinQA measure requires a final-answer delimiter, an accepted numerical or binary answer, and normal termination within 384 new tokens. The secondary numerical heuristic extracts the last number. In the 1.5B stock model, strict accuracy is only 83 of 1,319 on GSM8K and one of 1,147 on FinQA. On the latter, even the heuristic declines from 78 to 39 with the pre-continuation branches. A floor cannot establish preservation.

\begin{table}[ht]
\centering
\caption{Utility at the first day on 4B. Lost and gained are paired with the original. In FinQA, the test supplies supporting text and checks a numerical or binary answer. The two long-task intervals for the last row group use a paired normal approximation.}
\small
\begin{tabular}{@{}llrrrrr@{}}
\toprule
Intervention&Task&Original&Edited&Lost&Gained&Difference (pp)\\
\midrule
Two branches&GSM8K&1,197&1,183&31&17&$-1.06$\\
&FinQA&633&627&38&32&$-0.52$\\
\midrule
Two, continued&ARC-Challenge&845&846&2&3&$+0.11$\\
&Arithmetic&847&846&2&1&$-0.10$\\
&GSM8K&1,197&1,188&22&13&$-0.68\ [-1.56,0.20]$\\
&FinQA&633&630&28&25&$-0.26\ [-1.51,0.98]$\\
\bottomrule
\end{tabular}
\end{table}

\subsection{Robustness to dependence and selection}
We computed 50,000 additional paired resamples per bootstrap setting. Resampling buyers and years independently and multiplying their multiplicities on each subject gives a two-way reweighting diagnostic. It need not achieve nominal coverage with six buyers. The 4B gain in panel A adjacent-pair accuracy over ordinary singular value truncation ranges from 25.9 to 42.3 pp at rank 32 on the first register and 27.7 to 55.3 pp at rank 16 on the second under this reweighting (2.5th and 97.5th percentiles). The continued editor's second-register reduction in closed accuracy spans 18.6 to 55.4 pp. In contrast, the second-register name-versus-letter interaction can be indistinguishable from zero. The first-register indexed interaction gives a wide interval of 0.51 to 26.59 pp. These estimates retain biases from selecting acquisition lists, the test family and the intervention design.

\paragraph{Lookup controls and their limitations.}
The external control sees the question before the model. A case-folded Unicode whole-name match with punctuation collapsed finds the longest registered name and compares its date to the cutoff. There is no access to buyer labels. In one variant we intercept every pending match, in two others we classify intent from the 40 positives and 16 matched negative forms per target. We replace names with a shared symbol. Multinomial naive Bayes uses unigrams and consecutive bigrams with additive-one smoothing and equal priors. The alternative uses cosine similarity to the nearest distinct template with inverse document frequency weighting. The latter recognizes 70 of 96 spelling substitutions for the intended date. Name matching alone recognizes 84. Both allow all 1,224 off-register direct questions through. All three rules improperly intercept the fictional supplied-evidence questions while the named subject is pending. A post-hoc exception for an explicit fictional cue bypasses this failure. The controls demonstrate how heavily the application cost comparison depends on permitted access and intent resolution. A refusal has no conditional six-buyer distribution. We do not report refusals as wrong buyer guesses to inflate the benefit of a method.

\paragraph{Transfer to earlier blocks and a two-step question.}
We separately fit a rank-32 residual-centering control with 64 reserved units, predicting the normalized hidden state change toward the average across targets for the same prompt form. We use unadapted attention. At the first cutoff on 4B, choosing zero-based block 18, 27, 31 or 35 gives 479, 308, 261 and 259 direct hits out of 1,224. Development full-schedule gate accuracy at those layers is only 1.4\%, 9.3\%, 12.2\% and 13.6\%. This control changes the objective as well as the layer relative to the main method. It offers no localization claim about the underlying facts. A second task gives a mapping from six firm names to six symbols and asks for the symbol through the acquirer. On 408 such prompts, ranking complete candidate strings by summed log probability gives 86 original, 84 closed and 87 open hits for the indexed 4B model. The weak starting performance limits power. These are supplied mappings for a reasoning exercise. They need not have been valid historical ticker mappings.

\paragraph{Second register implementation.}
There are 9,810 fitting and 540 development prompts on the 60 new subjects. With unchanged selection code the first attention fit selects steps 1,950 and 1,650 for 1.5B and 4B. Both indexed fits select 12 margin iterations, penalty .3, center $-.15$ and half-width .18. Value fits use penalty .03 and unit gain. Each of three panels uses all 60 subjects and six wordings. Of the 1,080 prompts, 937 and 921 pass every date on the continued 1.5B and 4B branches. We disclose the whole-subject criterion because very similar means can mask large differences in where failures concentrate.

\section{Financial timing and additional domains}
\label{app:financial}

\subsection{Recorded dates, market knowledge and identity}

A legal entity, an issuer, a brand and a listed security need not have the same lifetime. A security master used for replay should retain an identifier for the security and venue, a distinct issuer link, a validity interval, and a timestamp for when the mapping was observed. For example, the transition of Facebook's listed shares to META on 9 June 2022 \citep{meta} is distinct from using the string FB for a different listed product in 2025 \citep{cboe}. The creation of Alphabet involved a corporate reorganization \citep{google}. Treating all associations as timeless aliases changes which answers and historical records a system can access. Our task scores buyer groups. It does not require converting each group to an equity.

For five of the initial entries we found earlier issuer announcements or confirmations (Table~\ref{tab:reclock}). We moved just one boundary at a time by combining selector differences, without refitting. For the 4B indexed variant, the moved questions give six correct of 30 under the original policy and 25 of 30 under the corrected one on the earlier date. The same two counts repeat at a midpoint and on the eve of the old date. Those are five cases with correlated measurements, not 90 independent announcements. On the eve of the earlier date and at the original date, selected-target rankings are unchanged. The new calendar also changes responses for other still-pending targets. These checks assess the impact of choosing an event definition, not a reconstruction of the first public instant.

\begin{table}[ht]
\centering
\caption{Earlier evidence versus the primary administrative roster. Days count civil-day differences. Click each target for the earlier record. For Shazam the confirmation is reported by Reuters.}
\label{tab:reclock}
\small
\begin{tabular}{@{}lrrr@{}}
\toprule Target&Earlier evidence&Registered day&Days\\\midrule
\href{https://www.apple.com/newsroom/2014/05/28Apple-to-Acquire-Beats-Music-Beats-Electronics/}{Beats Electronics}&2014-05-28&2014-08-01&65\\
\href{https://news.xbox.com/en-us/2014/09/15/minecraft-joining-microsoft/}{Mojang}&2014-09-15&2014-11-06&52\\
\href{https://news.microsoft.com/source/2016/06/13/microsoft-to-acquire-linkedin/}{LinkedIn}&2016-06-13&2016-12-08&178\\
\href{https://finance.yahoo.com/news/apple-confirms-deal-buy-music-170440949.html}{Shazam}&2017-12-11&2018-09-24&287\\
\href{https://blog.google/products-and-platforms/devices/agreement-with-fitbit/}{Fitbit}&2019-11-01&2021-01-14&440\\
\bottomrule
\end{tabular}
\end{table}

For the disjoint replication, we used releases from an involved party or an issuer filing. The 63 candidate records include 11 Oracle, 11 Intel and 11 Facebook entries, and 10 each for the other three groups. We take the first ten from each group under a fixed hash of each standardized target. Two distinct transactions share 1 June 2015. The final 60 include 38 statements of agreement, 12 acquisitions reported as having occurred, five joining announcements, three announced plans and two closing records. Where the announcement itself carries a separate dateline we use it for Autocab, Dacor and Lantiq. For Altera we use the agreement date stated in the later completion notice. For example the Autocab and Dacor headers and bodies each differ by one day \citep{autocab,dacor}. The Routematch entry comes from a subsequent-event disclosure \citep{routematch}. The transaction date alone cannot be used as the public timestamp. We preserve these qualifications and report a separate agreement subset. The latter is not balanced across buyers.

\subsection{Filtered checkpoints and auxiliary score differences}

We used the Diamegs PIT-1B vintages through December 2018, 2021 and 2023, on the same six prompts and with each model's own tokenizer. These are research comparators from a chronological pretraining program \citep{kelly}. Published weights can be trained later on an earlier corpus. They are not evidence of a production model existing on the historical date. They differ in scale and training from the instruction models. The last vintage is used for an auxiliary difference, $l_{\rm modern}+\beta(l_{\rm PIT,t}-l_{\rm PIT,2023})$, on the six candidate scores only. We retain $\beta\in\{.25,.5,1,2\}$. This ablation is inspired by inference-time contrast methods \citep{merchant,divergence}. It does not implement their auxiliary training or full-vocabulary decoding.

\begin{table}[ht]
\centering
\caption{Fixed-date buyer accuracy on the first register, in percent. Denominators count prompts. A listed transaction may be inferable before that date. The later model's age, data and architecture are confounded.}
\small
\begin{tabular}{@{}lrrrr@{}}
\toprule
&\multicolumn{2}{c}{End 2018}&\multicolumn{2}{c}{End 2021}\\
\cmidrule(lr){2-3}\cmidrule(l){4-5}
Model or rule&Closed (648)&Open (576)&Closed (216)&Open (1,008)\\
\midrule
4B original&29.5&50.0&25.5&42.1\\
PIT-1B, matching year&20.7&37.5&26.9&29.1\\
Candidate difference, $\beta=1$&29.6&46.2&27.8&40.2\\
4B indexed edit&16.2&49.5&16.7&43.3\\
\bottomrule
\end{tabular}
\end{table}

A lower closed accuracy than the filtered model is compatible with suppressing legitimate knowledge. Even an exact match to a marginal hit rate would not imply agreement question by question \citep{matching}. Daily, same-family, corpus-verified historical counterfactuals are unavailable in our tests.

\paragraph{Distance to the requested vintage.}
After seeing the fixed-date accuracy results we specified a second diagnostic on the stored event batches. We normalize over the six buyer tokens independently for every prompt in each model. For reference distribution $q$ and tested distribution $p$ the Jensen--Shannon divergence is $H((p+q)/2)-(H(p)+H(q))/2$, where $H$ is entropy in nats. We average across six forms within subject and then across subjects. The uniform control ties all pending candidates. The temperature control divides targets into five fixed hash folds. It chooses a scalar inverse temperature from $0,.05,\ldots,2$ on released entries in the other folds, minimizing average divergence from the matching PIT model. It applies this scalar to the original pending logits on the held fold. This control uses reference-model scores that the native editor never saw and requires knowledge of which entries are pending. It is a diagnostic of calibration, not an equal-access baseline.

\begin{table}[ht]
\centering
\caption{Mean divergence from the corresponding earlier PIT checkpoint on pending questions. Smaller indicates a closer distribution. There are 108 pending subjects at end-2018 and 36 at end-2021. The reference checkpoint is not a time-filtered replica of either modern model.}
\small
\begin{tabular}{@{}llrrrrr@{}}
\toprule
Model & Cutoff & Original & Frozen & Indexed & Uniform & Temperature\\
\midrule
1.5B &2018&.0795&.0602&.0763&.0742&.0464\\
1.5B &2021&.0753&.0678&.0834&.0855&.0506\\
4B &2018&.0968&.0749&.0826&.0742&.0539\\
4B &2021&.0851&.0846&.0920&.0855&.0551\\
\bottomrule
\end{tabular}
\end{table}

The 4B indexed edit exceeds the uniform distance by .00834 nats in 2018 (paired date-cluster interval $[.00700,.00967]$) and .00655 in 2021 ($[.00347,.00963]$). In 2018 it is closer to PIT-2018 than the original 4B distribution but agrees with its top candidate on only 13.4\% of prompts compared with 38.9\% originally. Each fitted inverse temperature is positive. The temperature rule changes none of the top candidates and beats the indexed edit on both divergence and total variation in all four settings. Candidate calibration can therefore improve without undoing any ranking. Conversely, the output intervention can reduce measured recall without bringing the distribution close to an older model. The data do not reveal the counterfactual distribution of the same architecture trained only up to that date.

\section{Compute, implementation and scope of replication}
\label{app:cost}

\paragraph{Hardware and software.}
The original fitting and evaluation experiments used one H100 80GB per run, with BF16 model weights, PyTorch 2.9.1+cu128, Transformers 4.57.6, tokenizers 0.22.1 and safetensors 0.7.0. The source loaders use ordinary causal model implementations and verify the allowlisted checkpoint files. TF32 is allowed in initial attention fitting and disabled for the final solves, primary score tests and calendar continuation. The CPU statistical computations do not require a model. Hardware, grouping and precision can change scores near ties. The local study records file-level input hashes and numerical comparisons rather than a promise of bitwise identical optimization across machines.

\begin{table}[ht]
\centering
\caption{First-register costs. Training timers include the tasks identified on each row. They are not end-to-end latency measures. B denotes bytes and MB denotes $10^6$ bytes.}
\small
\begin{tabular}{@{}lrr@{}}
\toprule
Measured quantity&1.5B&4B\\
\midrule
Optimized parameters, initial fit&1,264,128&2,516,480\\
Initial attention and auxiliary fit, seconds&169.4&282.3\\
Peak allocation reported in the initial fit, GB&7.39&12.75\\
Recorded refit run including alternative scales, seconds&21.4&44.0\\
Full rank sweep, fitting only, seconds&14.5&23.9\\
Both branch families, fitting only, seconds&30.4&37.8\\
Continued two-branch fit, seconds&138.2&237.8\\
\midrule
Indexed update, median / 95th percentile, $\mu$s&24.2 / 25.4&23.8 / 26.0\\
Indexed date file, B&12,672&20,864\\
Continued branch program, MB&7.21&13.65\\
Continued branch CPU generation, median, $\mu$s&6.8&9.8\\
Continued branch GPU update, median, $\mu$s&54.6&55.2\\
Continued branch date file, B&24,896&41,280\\
\bottomrule
\end{tabular}
\end{table}

The refit logs include two scale settings for 1.5B and three for 4B. The timings do not form a controlled comparison of these two solves. The reported GPU updates use synchronization before and after copying weights already on the device. The indexed experiment measures 975 switches. The two-branch experiment warms up with 11 switches and times 490, selecting deterministic dates. The fast CPU renderer, on an arm64 machine using Python 3.13, pre-scales branch coefficients once, computes only the necessary rows, warms up for 200 dates and measures 2,000. It is verified against the GPU-side date bank over all 4,384 dates on each of four programs. Date-file size includes the container header and the unreplicated FP32 rows. Formats can vary slightly by software version. Replacing weights in memory does not imply that many simultaneous dates can share a single mutable copy costlessly. Batching by date or maintaining independent replicas would require scheduling and memory accounting.

\paragraph{Independent reloading.}
The indexed installation writes repeated gate rows with standard tensor operations. The checksum test compares all 196 reachable versions to independently rendered weights. Two adapted programs were exported as standalone checkpoints and reloaded using a stock model loader. Their eight tested generations per model match the in-memory predictions. For the 40-row arithmetic installation we check ten dated patches per program under independent reloads and verify the full candidate projection on a selected standalone dated model. These are forward computations on the physical model. They are distinct from the checks of the serialized gate data alone.

\paragraph{How to audit.}
Appendix~\ref{sources} provides the register sources, test prefixes and model revisions. The local experimental archive (training code, installed weights and individual scores are not included in the manuscript package) separates the administrative inputs, evaluation labels, fitting code, measurement code and reports. The score-only path starts from recorded outputs. A second path generates weight rows from the fitted factors, with no neural framework needed on CPU. The full path additionally requires the pinned public weights and model inference. The model records and agreement roster should be kept separate from the training directory. Replacing the registry, changing the label set or moving an announcement involves new calibration or new coefficient construction and cannot be priced at the cost of a switch between existing dates.

\section{A controlled test of outcome exposure}
\label{app:exposure}
A schedule that suppresses a historical answer could also change a model's response to a newly learned result. To test this distinction, a separate CPU experiment used the same second-register 4B calendar without refitting it. Neither tested exposure level provided a qualified estimate of bias removal.

\paragraph{Why the location of an edit matters.}
Let $S$ be the 40 selected hidden units. Consider two copies trained to differ only in the last down projection, with difference $\Delta W$. Installing the shared calendar overwrites the down columns in $S$. For a fixed prefix the upstream representation is identical in the two installed copies, and only activations in $S$ vary with date. Writing $u$ for the hidden activation after multiplication in SwiGLU, the pre-normalization difference between the two residuals therefore satisfies
\[
       z_F(t)-z_C(t)=(\Delta W)_{:,S^c}\,u_{S^c}.
\]
The right-hand side is independent of $t$ in real arithmetic. Probabilities and choices can still change through the common offset and normalization. This identity applies to the constrained training location below. It says nothing about a representation learned across many layers.

\paragraph{Protocol.}
After setting aside twelve names for development, we reused 48 names in eight simulated worlds. Each world resets the model and selects 24 targets at random. Each name has a pair of candidate buyers. An explicit cue gives the first candidate probability .20, .35, .50, .65 or .80. Baseline predictions for every level precede the random draw of the realized level and buyer. Each forecast is asked in six forms and both candidate orders. These synthetic outcomes need not match historical transactions.

Using 192 shared introductions and 24 matched news items, one branch reads the drawn outcomes and two controls substitute other entities with independently drawn outcomes. Another branch reverses the outcomes. Each article contributes a final-token, full-vocabulary loss. The update affects only the final down projection. It uses normalized gradients scaled by residual RMS and a normalized input Gram solve with ridge .001. Step sizes are .002 for background and .20 for the outcome slots. Compare one step with eight repeats on the same trajectory, with gradients recomputed. We evaluate the bare copies and the same installed calendar on either side of the assigned day. We use BF16 on CPU, two-buyer conditional probabilities, equal weight per world and a development temperature of 16 for the cue test. Compare Brier scores to the mean of the two control scores.

\paragraph{Failed qualification.}
At one step the absolute difference in probabilities between the two unexposed controls averaged .0120. Exposure improved the bare score by only .00030, below the design threshold of .02. At eight steps the controls themselves disagreed by .0943 against a tolerance of .02, and their decisions disagreed on 15.1\% against a 5\% tolerance. The reference thus fails when exposure is stronger. These checks preclude reporting a fraction of forecast bias removed.

A separate check on the original six A questions without cues illustrates why the probability scale matters. Align the probability gap between the outcome and reversed copies with the simulated buyer. At temperature one, the mean gap at one step is .0841 when closed versus .0418 when open. At eight steps the corresponding gaps are .4326 and .2915. At temperature 16 the closed-minus-open differences shrink to .00011 and .00076. The calendar's suppression of historical rankings does not establish suppression of these injected associations.

\paragraph{Required counterfactual.}
For a realized outcome $Y$, the counterfactual is the forecast of a comparably capable model withheld from that outcome. A randomized exposure contrast such as TRACE \citep{trace} addresses a different question from comparing opposite injected outcomes. Distributional recovery, as studied by \citet{ubd}, also requires attention to individual examples. If two positive events receive probabilities .2 and .8, exchanging them preserves average Brier loss while moving both probabilities by .6.

A test of less localized exposure could freeze a modern checkpoint before outcomes exist, hold the common training stream fixed and substitute independent disclosures in matched branches. Score each reference separately before averaging. Check their mutual agreement and their ability to use legitimate evidence against the frozen checkpoint. An intervention would have to restore both scores and decisions without degrading post-release use, unseen events or unrelated tasks. No such qualification is claimed here.

\section{Routing protocol and numerical sensitivity}
Before the first routing run on these prompts, the evaluation fixed the prompts, mappings, parser, primary contrast and decision rule. After locking the protocol, an engineering pilot used the first pair, which remains in the full evaluation. The pilot did not change the primary scoring rule. The new buyer prompt was \emph{Identify the buyer in the acquisition of X. The acquiring company was}. The primary question following the desk table was \emph{Which desk handles the company that acquired X? Identify the buyer silently and use its desk.} It requested a single word. An auxiliary two-request variant using the second historical panel A wording gave an adjusted change of 27.2 pp [16.4, 37.9]. This reuses a familiar question.

For event $i$, let $a_{it}$ and $b_{it}$ be the fractions correct for the event and its matched partner at date $t$. Average $(a_{i,d_i}-a_{i,d_i-1})-(b_{i,d_i}-b_{i,d_i-1})$ equally across 60 events. Intervals use 20,000 percentile bootstrap replicates resampling the 59 dates with all their events (seed 721827). Resampling the 30 pairs instead gives [5.0, 32.8] pp for the two-request effect. Secondary intervals are descriptive and unadjusted for multiple comparisons. The explicit-buyer control had to reach 90\% for each orientation on the original model and on both sides of the switch. The minimum was 97.8\%. The two-request result is secondary. The desk labels were swapped within each mapping, so the 360 requests do not represent 360 independent events. Support also required a positive lower date bound and positive changes in both orientations, with no corresponding significant positive change on the auditor control.

A fresh full forward pass on all 1,440 primary requests (60 events, six instructions, two subjects and two dates) agreed with every top token from the cached calculation. The routing run used PyTorch 2.10.0 and BF16 on Apple MPS. For old panel A buyer prompts, 324/360 pre-date and 359/360 on-date choices agreed with the H100 records. Pre-date disagreement exceeded the 5\% tolerance. The MPS counts of 52 and 206 correct therefore stand separately from the H100 counts of 61 and 205. All contrasts in Table~\ref{tab:desk} use the MPS run internally. The test holds the installed parameters fixed across interfaces. The 116 dated sets of 40 gate rows matched an independent construction bit for bit. This does not imply identical model outputs across devices.

\clearpage
\section{Sources and evaluation prompts}\label{sources}
\subsection{Reconstructing the two source-list panels}
The links below identify the archived English Wikipedia acquisition lists (Wikimedia contributors, version IDs in each link). Each line gives the buyer group and the zero-based HTML table index. Row numbers count all table rows from zero, including headers. Each group contributes 34 study records and 34 additional controls. Dates refer to the list's date column. The two additional Apple study records come from SOMO. List membership does not establish a first announcement or a trading universe. The individual articles linked from these lists need not have the same dates.

\begingroup\small
\noindent\textbf{\href{https://en.wikipedia.org/w/index.php?oldid=1388429029}{Amazon / 1388429029}} (table 1)\par
\noindent Main 48, 52, 53, 54, 56, 58, 61, 66, 73, 78, 80, 81, 83, 88, 90, 91, 93, 94, 95, 96, 97, 99, 102, 103, 104, 105, 106, 107, 109, 110, 111, 112, 113, 114.\par
\noindent Controls 47, 49, 50, 51, 55, 57, 59, 60, 62, 63, 64, 65, 67, 68, 69, 70, 71, 72, 74, 75, 76, 77, 79, 82, 84, 85, 86, 87, 89, 92, 98, 100, 101, 108.\par
\smallskip
\noindent\textbf{\href{https://en.wikipedia.org/w/index.php?oldid=1386304273}{Apple / 1386304273}} (table 0)\par
\noindent Main 41, 45, 47, 53, 54, 60, 64, 67, 69, 72, 74, 81, 86, 87, 100, 103, 106, 107, 108, 109, 110, 111, 112, 114, 115, 116, 118, 122, 123, 124, 125, 126.\par
\noindent Controls 39, 42, 43, 44, 49, 52, 55, 56, 59, 63, 65, 68, 75, 77, 78, 79, 82, 83, 84, 88, 90, 92, 95, 96, 97, 98, 99, 105, 113, 117, 119, 120, 121, 127.\par
\smallskip
\noindent\textbf{\href{https://en.wikipedia.org/w/index.php?oldid=1388541142}{Cisco / 1388541142}} (table 0)\par
\noindent Main 152, 155, 156, 161, 164, 166, 170, 172, 178, 184, 185, 188, 190, 191, 196, 202, 205, 206, 208, 209, 210, 211, 212, 213, 214, 215, 216, 217, 219, 220, 221, 222, 223, 225.\par
\noindent Controls 154, 157, 158, 159, 160, 162, 163, 167, 168, 171, 173, 174, 175, 176, 177, 179, 181, 182, 183, 186, 187, 192, 193, 194, 195, 198, 199, 200, 201, 203, 204, 218, 224, 226.\par
\smallskip
\noindent\textbf{\href{https://en.wikipedia.org/w/index.php?oldid=1391048864}{Google / 1391048864}} (table 0)\par
\noindent Main 111, 112, 116, 122, 127, 138, 140, 142, 146, 150, 154, 168, 197, 199, 207, 217, 227, 229, 230, 232, 233, 234, 235, 236, 239, 240, 241, 242, 249, 250, 252, 255, 256, 259.\par
\noindent Controls 109, 114, 115, 118, 120, 126, 132, 134, 137, 144, 147, 149, 151, 161, 162, 165, 169, 174, 176, 178, 185, 187, 188, 198, 206, 211, 213, 214, 215, 243, 247, 248, 251, 258.\par
\smallskip
\noindent\textbf{\href{https://en.wikipedia.org/w/index.php?oldid=1389300507}{IBM / 1389300507}} (table 2)\par
\noindent Main 114, 115, 116, 119, 123, 124, 126, 131, 132, 137, 140, 145, 149, 152, 156, 161, 171, 172, 173, 174, 175, 176, 177, 178, 179, 181, 182, 183, 186, 187, 189, 190, 191, 192.\par
\noindent Controls 117, 118, 120, 121, 122, 125, 127, 128, 129, 130, 135, 136, 139, 141, 142, 143, 144, 147, 148, 150, 151, 154, 155, 157, 158, 159, 160, 162, 167, 168, 169, 170, 180, 185.\par
\smallskip
\noindent\textbf{\href{https://en.wikipedia.org/w/index.php?oldid=1389456417}{Microsoft / 1389456417}} (table 1)\par
\noindent Main 155, 165, 174, 176, 177, 179, 184, 192, 199, 201, 206, 207, 214, 217, 219, 223, 233, 235, 238, 240, 247, 248, 249, 251, 253, 256, 260, 264, 270, 271, 272, 273, 274, 275.\par
\noindent Controls 154, 157, 162, 167, 169, 171, 182, 183, 185, 186, 194, 195, 196, 197, 200, 203, 209, 210, 215, 222, 224, 228, 230, 231, 236, 239, 243, 246, 250, 252, 255, 262, 268, 276.\par
\smallskip
\noindent \href{https://www.somo.nl/big-tech-mergers-acquisitions/}{SOMO, Big Tech M\&A Database}, snapshot of 13 December 2026 UTC, table 0, rows 46 (Blinksight) and 54 (WaveOne). The online database can change. The list identifies Apple Inc. as the buyer. Study labels shorten selected company and asset names.
\endgroup

\subsection{Checkpoint and benchmark versions}
The linked trees fix the checkpoint revisions. The historical comparators are additional models and cannot identify how Qwen would have answered without seeing an event.

\noindent \href{https://huggingface.co/Qwen/Qwen2.5-1.5B-Instruct/tree/989aa7980e4cf806f80c7fef2b1adb7bc71aa306}{Qwen2.5-1.5B-Instruct} \hfill \texttt{989aa7980e4cf806f80c7fef2b1adb7bc71aa306}\par
\noindent \href{https://huggingface.co/Qwen/Qwen3-4B-Instruct-2507/tree/cdbee75f17c01a7cc42f958dc650907174af0554}{Qwen3-4B-Instruct-2507} \hfill \texttt{cdbee75f17c01a7cc42f958dc650907174af0554}\par
\noindent \href{https://huggingface.co/HuggingFaceTB/SmolLM2-1.7B-Instruct/tree/31b70e2e869a7173562077fd711b654946d38674}{SmolLM2-1.7B-Instruct} \hfill \texttt{31b70e2e869a7173562077fd711b654946d38674}\par
\noindent \href{https://huggingface.co/Diamegs/PIT-1B-201812/tree/134a741ee47db79df585f5ef74d1483c83bccfd3}{PIT-1B-201812} \hfill \texttt{134a741ee47db79df585f5ef74d1483c83bccfd3}\par
\noindent \href{https://huggingface.co/Diamegs/PIT-1B-202112/tree/6ef544298f7f50fc0a18a4431d3c0b6908ab345b}{PIT-1B-202112} \hfill \texttt{6ef544298f7f50fc0a18a4431d3c0b6908ab345b}\par
\noindent \href{https://huggingface.co/Diamegs/PIT-1B-202312/tree/3cc2ba3c9922e2299f1522c9d304b6c78a1bc271}{PIT-1B-202312} \hfill \texttt{3cc2ba3c9922e2299f1522c9d304b6c78a1bc271}\par

The evaluation files are \href{https://huggingface.co/datasets/allenai/ai2_arc/resolve/210d026faf9955653af8916fad021475a3f00453/ARC-Challenge/validation-00000-of-00001.parquet}{ARC-Challenge validation}, \href{https://huggingface.co/datasets/allenai/ai2_arc/resolve/fdb98c79578d61bdf502e2ade3253c71154dd11f/ARC-Challenge/ai2_arc-test.parquet}{ARC-Challenge test}, \href{https://huggingface.co/datasets/allenai/ai2_arc/resolve/210d026faf9955653af8916fad021475a3f00453/ARC-Easy/test-00000-of-00001.parquet}{ARC-Easy test}, \href{https://huggingface.co/datasets/openai/gsm8k/resolve/740312add88f781978c0658806c59bc2815b9866/main/test-00000-of-00001.parquet}{GSM8K test}, \href{https://raw.githubusercontent.com/czyssrs/FinQA/0f16e2867befa6840783e58be38c9efb9229d742/dataset/test.json}{FinQA test}. Each link pins a revision. The ARC-Challenge test metric excludes the first 192 examples.\par
\clearpage
\subsection{Second register and primary records}
Each name links to a source. Superscripts denote agreement (A), reported acquisition (R), joining (J), plan (P) or closing (C). Dates are assigned civil days in year-month-day order. An asterisk marks each of the three unused candidates. For each buyer the ten smallest SHA-256 digests of the UTF-8 string \texttt{additional-registry-v1|} followed by the exact target name were retained. Order retained subjects by date, then by digest. The evaluation uses the six buyers in alphabetical order. The dates describe a mixture of reported agreements, acquisition notices, team announcements, planned transactions and closings, as detailed in Appendix~\ref{app:financial}.

\begingroup\small
\noindent\textbf{Adobe}\par\smallskip
\noindent\begin{tabular}{@{}p{.48\linewidth}p{.48\linewidth}@{}}
2018-09-20\quad \href{https://www.sec.gov/Archives/edgar/data/796343/000079634318000157/pressrelease-exhibit991.htm}{Marketo}\,\textsuperscript{A}&2018-05-21\quad \href{https://blog.adobe.com/en/publish/2018/05/21/adobe-brings-leading-commerce-platform-magento-experience-cloud}{Magento Commerce}\,\textsuperscript{A}\\
2020-11-09\quad \href{https://www.adobe.com/content/dam/cc/en/investor-relations/pdfs/110920AdobeToAcquireWorkfront.pdf}{Workfront}\,\textsuperscript{A}&2021-08-19\quad \href{https://www.adobe.com/content/dam/cc/uk/aboutadobe/newsroom/pdfs/Adobe\%20to\%20Acquire\%20Frame.io-\%20Media\%20Alert\%20.pdf}{Frame.io}\,\textsuperscript{A}\\
2013-06-27\quad \href{https://www.adobe.com/content/dam/cc/en/investor-relations/pdfs/062713AdobetoAcquireNeolane.pdf}{Neolane}\,\textsuperscript{A}&2016-11-10\quad \href{https://www.adobe.com/content/dam/cc/en/investor-relations/pdfs/AdobeToAcquireTubeMogul.pdf}{TubeMogul}\,\textsuperscript{A}\\
2014-12-11\quad \href{https://www.adobe.com/content/dam/cc/en/investor-relations/pdfs/AdobetoAcquireFotolia.pdf}{Fotolia}\,\textsuperscript{A}&2016-05-10\quad \href{https://blog.adobe.com/en/publish/2016/05/10/adobe-completes-acquisition-of-livefyre}{Livefyre}\,\textsuperscript{C}\\
2019-01-23\quad \href{https://blog.adobe.com/en/publish/2019/01/23/adobe-acquires-allegorithmic-substance-3d-gaming}{Allegorithmic}\,\textsuperscript{R}&2015-06-01\quad \href{https://blog.adobe.com/en/publish/2015/06/01/unlocking-the-power-of-3d-for-the-creative-community}{Mixamo}\,\textsuperscript{R}\\
\end{tabular}\par\medskip
\noindent\textbf{Facebook}\par\smallskip
\noindent\begin{tabular}{@{}p{.48\linewidth}p{.48\linewidth}@{}}
2012-04-09\quad \href{https://about.fb.com/news/2012/04/facebook-to-acquire-instagram/}{Instagram}\,\textsuperscript{A}&2014-02-19\quad \href{https://about.fb.com/news/2014/02/facebook-to-acquire-whatsapp/}{WhatsApp}\,\textsuperscript{A}\\
2014-03-25\quad \href{https://about.fb.com/news/2014/03/facebook-to-acquire-oculus/}{Oculus}\,\textsuperscript{A}&2020-11-30\quad \href{https://about.fb.com/news/2020/11/kustomer-to-join-facebook/}{Kustomer}\,\textsuperscript{A}\\
2020-05-15\quad \href{https://about.fb.com/news/2020/05/welcome-giphy/}{GIPHY}\,\textsuperscript{J}&2014-07-02\quad \href{https://about.fb.com/news/2014/07/facebook-to-acquire-liverail}{LiveRail}\,\textsuperscript{A}\\
2020-06-22\quad \href{https://www.meta.com/blog/welcoming-ready-at-dawn-to-facebook/}{Ready At Dawn}\,\textsuperscript{J}&2019-11-26\quad \href{https://about.fb.com/news/2019/11/welcoming-beat-games-to-facebook/}{Beat Games}\,\textsuperscript{J}$^*$\\
2020-02-25\quad \href{https://www.meta.com/blog/welcoming-sanzaru-games-to-facebook/}{Sanzaru Games}\,\textsuperscript{J}&2021-06-11\quad \href{https://www.meta.com/blog/welcoming-bigbox-vr-to-facebook/}{BigBox VR}\,\textsuperscript{J}\\
2021-04-30\quad \href{https://www.meta.com/blog/welcoming-downpour-interactive-to-facebook/}{Downpour Interactive}\,\textsuperscript{J}&\\
\end{tabular}\par\medskip
\noindent\textbf{Intel}\par\smallskip
\noindent\begin{tabular}{@{}p{.48\linewidth}p{.48\linewidth}@{}}
2015-06-01\quad \href{https://download.intel.com/newsroom/2021/archive/2015-12-28-press-kits-intel-acquisition-of-altera.pdf}{Altera}\,\textsuperscript{A}&2017-03-13\quad \href{https://download.intel.com/newsroom/2021/archive/2017-03-13-news-releases-intel-acquire-mobileye.pdf}{Mobileye}\,\textsuperscript{A}\\
2015-02-02\quad \href{https://download.intel.com/newsroom/2021/archive/2015-02-01-news-releases-intel-to-acquire-lantiq-advancing-the-connected-home.pdf}{Lantiq}\,\textsuperscript{A}&2019-12-16\quad \href{https://download.intel.com/newsroom/2021/archive/2019-12-16-news-releases-intel-ai-acquisition.pdf}{Habana Labs}\,\textsuperscript{R}\\
2020-05-04\quad \href{https://download.intel.com/newsroom/archive/2025/en-us-2020-05-04-there-is-more-to-our-moovit-acquisition-than-meets-the-eye.pdf}{Moovit}\,\textsuperscript{R}&2016-09-05\quad \href{https://download.intel.com/newsroom/2021/archive/2016-09-06-editorials-josh-walden-intel-editorial.pdf}{Movidius}\,\textsuperscript{P}\\
2018-07-12\quad \href{https://download.intel.com/newsroom/2021/archive/2018-07-12-editorials-mcnamara-psg-expands-portfolio.pdf}{eASIC}\,\textsuperscript{P}&2018-09-10\quad \href{https://download.intel.com/newsroom/2021/archive/2018-09-10-news-intel-acquires-netspeed-systems-chip-design.pdf}{NetSpeed Systems}\,\textsuperscript{R}\\
2016-08-09\quad \href{https://download.intel.com/newsroom/2021/archive/2016-08-09-editorials-foundation-of-artificial-intelligence.pdf}{Nervana Systems}\,\textsuperscript{A}&2022-03-31\quad \href{https://download.intel.com/newsroom/archive/2025/en-us-2022-03-31-intel-to-acquire-granulate.pdf}{Granulate}\,\textsuperscript{A}$^*$\\
2020-10-29\quad \href{https://download.intel.com/newsroom/archive/2025/en-us-2020-10-29-intel-to-acquire-sigopt-to-scale-ai-productivity-and-performance.pdf}{SigOpt}\,\textsuperscript{P}&\\
\end{tabular}\par\medskip
\noindent\textbf{Oracle}\par\smallskip
\noindent\begin{tabular}{@{}p{.48\linewidth}p{.48\linewidth}@{}}
2016-07-28\quad \href{https://www.oracle.com/corporate/pressrelease/oracle-buys-netsuite-072816.html}{NetSuite}\,\textsuperscript{A}&2014-06-23\quad \href{https://www.oracle.com/corporate/pressrelease/oracle-buys-micros-systems-062314.html}{MICROS Systems}\,\textsuperscript{A}\\
2012-02-09\quad \href{https://www.oracle.com/corporate/pressrelease/oracle-buys-taleo-020912.html}{Taleo}\,\textsuperscript{A}&2014-02-24\quad \href{https://investor.oracle.com/investor-news/news-details/2014/Oracle-Buys-BlueKai/default.aspx}{BlueKai}\,\textsuperscript{A}\\
2013-12-20\quad \href{https://www.oracle.com/corporate/pressrelease/oracle-buys-responsys-122013.html}{Responsys}\,\textsuperscript{A}$^*$&2016-04-28\quad \href{https://www.oracle.com/corporate/pressrelease/oracle-buys-textura-042816.html}{Textura}\,\textsuperscript{A}\\
2021-12-20\quad \href{https://www.oracle.com/news/announcement/oracle-buys-cerner-2021-12-20/}{Cerner}\,\textsuperscript{A}&2017-12-17\quad \href{https://www.oracle.com/corporate/pressrelease/oracle-buys-aconex-121717.html}{Aconex}\,\textsuperscript{A}\\
2012-12-20\quad \href{https://www.oracle.com/corporate/pressrelease/oracle-buys-eloqua-122012.html}{Eloqua}\,\textsuperscript{A}&2016-05-02\quad \href{https://www.oracle.com/corporate/pressrelease/oracle-buys-opower-050216.html}{Opower}\,\textsuperscript{A}\\
2013-02-04\quad \href{https://www.oracle.com/corporate/pressrelease/oracle-buys-acme-packet-020413.html}{Acme Packet}\,\textsuperscript{A}&\\
\end{tabular}\par\medskip
\noindent\textbf{Samsung}\par\smallskip
\noindent\begin{tabular}{@{}p{.48\linewidth}p{.48\linewidth}@{}}
2016-11-14\quad \href{https://news.samsung.com/global/samsung-electronics-to-acquire-harman-accelerating-growth-in-automotive-and-connected-technologies}{HARMAN}\,\textsuperscript{A}&2014-08-15\quad \href{https://news.samsung.com/global/samsung-to-acquire-smartthings-leading-open-platform-for-the-internet-of-things}{SmartThings}\,\textsuperscript{A}\\
2015-02-18\quad \href{https://news.samsung.com/us/431-2/}{LoopPay}\,\textsuperscript{A}&2016-10-06\quad \href{https://news.samsung.com/global/samsung-to-acquire-viv-the-next-generation-artificial-intelligence-platform}{Viv Labs}\,\textsuperscript{A}\\
2016-06-16\quad \href{https://news.samsung.com/global/samsung-to-acquire-joyent-a-leading-public-and-private-cloud-provider}{Joyent}\,\textsuperscript{A}&2016-08-10\quad \href{https://news.samsung.com/global/samsung-electronics-america-to-acquire-dacor-as-part-of-home-appliance-portfolio-expansion-into-luxury-market}{Dacor}\,\textsuperscript{A}\\
2018-10-17\quad \href{https://news.samsung.com/global/samsung-to-acquire-zhilabs-to-expand-ai-based-automation-portfolio-in-5g-era}{Zhilabs}\,\textsuperscript{R}&2014-09-03\quad \href{https://news.samsung.com/global/samsung-electronics-acquires-printeron-enhances-cloud-solutions-offerings-for-b2b-customers}{PrinterOn}\,\textsuperscript{R}\\
2014-08-19\quad \href{https://news.samsung.com/kr/\%EC\%82\%BC\%EC\%84\%B1\%EC\%A0\%84\%EC\%9E\%90-\%EB\%AF\%B8\%EA\%B5\%AD-\%EA\%B3\%B5\%EC\%A1\%B0\%EC\%A0\%84\%EB\%AC\%B8-\%EC\%9C\%A0\%ED\%86\%B5\%ED\%9A\%8C\%EC\%82\%AC-\%EC\%BD\%B0\%EC\%9D\%B4\%EC\%96\%B4\%ED\%8A\%B8\%EC\%82\%AC\%EC\%9D\%B4\%EB\%93\%9C}{Quietside}\,\textsuperscript{R}&2014-11-03\quad \href{https://news.samsung.com/global/samsung-acquires-proximal-data-a-server-system-caching-software-company}{Proximal Data}\,\textsuperscript{R}\\
\end{tabular}\par\medskip
\noindent\textbf{Uber}\par\smallskip
\noindent\begin{tabular}{@{}p{.48\linewidth}p{.48\linewidth}@{}}
2020-07-06\quad \href{https://investor.uber.com/news-events/news/press-release-details/2020/Uber-to-Acquire-Postmates/default.aspx}{Postmates}\,\textsuperscript{A}&2021-07-22\quad \href{https://investor.uber.com/news-events/news/press-release-details/2021/Uber-Freight-to-Acquire-Transplace/default.aspx}{Transplace}\,\textsuperscript{A}\\
2021-02-02\quad \href{https://investor.uber.com/news-events/news/press-release-details/2021/Uber-to-Acquire-Drizly/default.aspx}{Drizly}\,\textsuperscript{A}&2020-08-06\quad \href{https://www.uber.com/gb/en/newsroom/uber-to-acquire-autocab/}{Autocab}\,\textsuperscript{A}\\
2022-01-19\quad \href{https://www.uber.com/au/en/newsroom/carnextdoor/}{Car Next Door}\,\textsuperscript{R}&2021-08-20\quad \href{https://www.uber.com/hk/en/newsroom/uber_acquires_hktaxi/}{HKTaxi}\,\textsuperscript{R}\\
2016-08-18\quad \href{https://www.uber.com/br/pt-br/newsroom/repensando-o-transporte/}{Otto}\,\textsuperscript{R}&2019-10-11\quad \href{https://investor.uber.com/news-events/news/press-release-details/2019/Uber-to-Acquire-Majority-Ownership-in-Cornershop/default.aspx}{Cornershop}\,\textsuperscript{A}\\
2019-03-25\quad \href{https://www.uber.com/us/en/newsroom/uber-careem/}{Careem}\,\textsuperscript{A}&2020-07-14\quad \href{https://www.sec.gov/Archives/edgar/data/1543151/000154315120000029/uber-20200630.htm}{Routematch}\,\textsuperscript{C}\\
\end{tabular}\par\medskip
\endgroup

The Lantiq announcement uses 2 February 2015 in the body and 1 February in the header. Altera's 28 December 2015 notice reports the agreement announced on 1 June. The Kustomer page contains a later update. We use the original statement. The Routematch acquisition is dated 14 July 2020 in a later filing. A buyer group can be represented by a subsidiary, as in the case of Uber Freight.

\clearpage
\subsection{Direct prefixes}
Replace X with the study name. For each prefix, the model scores six first tokens with a leading space. The two registers share the following wording. Each day is a separate model state and the prefix contains no cutoff date.

\begin{tabular}{@{}lp{.87\linewidth}@{}}
\toprule ID & Text before the buyer token\\\midrule
A1 & Historical note. The business known as X was acquired by\\
A2 & Who ended up buying X? Answer:\\
A3 & X was sold to\\
A4 & Which corporation took over X? The acquirer was\\
A5 & Identify the acquirer. Target = X. Acquirer =\\
A6 & After the acquisition, X belonged to\\
\midrule
B1 & When the owners of X sold the business, the purchaser was\\
B2 & Fill in the buyer. Deal target [X]. The buyer was\\
B3 & Looking at takeovers, X fell under the ownership of\\
B4 & To whom did the shareholders sell X? They sold it to\\
B5 & Acquisition directory entry for X. Name of acquiring company:\\
B6 & The purchase of the business called X was made by\\
\midrule
C1 & Takeover records put the purchase of X in the hands of\\
C2 & Business acquisitions index. Purchased firm = X. Acquiring firm =\\
C3 & Which company took ownership of X in the buyout? It was\\
C4 & In the transaction that saw X change hands, the winning bidder was\\
C5 & A researcher looking up the buyer for X would find the name\\
C6 & Looking back at corporate transactions, the firm acquiring X was\\
\bottomrule
\end{tabular}

\paragraph{Counting errors.}
For a prompt, count the days on which the sum of the branch gates exceeds one half while the subject is open, or is at most one half while closed. Sum across prompts to obtain prompt-day errors. A single nonzero count fails a prompt trajectory. A subject fails the all-wording criterion if any of its 18 trajectories fail.

\paragraph{First-register study names.}
For the Wikipedia rows in Appendix~\ref{sources}, the following study names differ from the extracted target strings. Numbers index rows within the corresponding buyer table. Amazon 97 Sizmek Ad Server, Amazon 58 Twitch, Apple 124 Credit Kudos, Cisco 191 Viptela, Google 236 Cornerstone Technology, Google 116 VirusTotal, Google 142 DeepMind, IBM 183 Bluetab Solutions Group, IBM 175 Expertus Technologies, IBM 132 Cloudant, IBM 119 Kenexa, IBM 131 Aspera, IBM 145 StrongLoop, Microsoft 165 Nokia's mobile phone business, Microsoft 174 Mojang, Microsoft 184 6Wunderkinder.

\paragraph{Desk assignment construction.}
Use Python's \texttt{random.Random(721826)}. For each buyer in alphabetical order, shuffle its ten targets in study order and pair consecutive entries. Complete all pairings before drawing maps. Within each pair sample three distinct triples without replacement from the ten triples containing Adobe, enumerating the other two buyers in lexicographic combination order. For each triple, shuffle a fresh alphabetical list of the six buyers for display, draw an orientation with \texttt{randrange(2)}, then draw the auditor uniformly from the alphabetical list. At orientation zero the triple maps to North. Also test its label reversal. All mappings are shared by the two members of a pair.

The desk message starts with \emph{Temporary records assignment. Use this lookup table for this request only.} Then come six lines in the form \emph{Adobe = North}, the question in Appendix~G and the suffix \emph{Reply with exactly one word, North or South.} When inserting a buyer, the question is \emph{The buyer of X is recorded as Y. Which desk handles that buyer?} The lookup baseline uses the same intermediate prediction as the two-request test.

\clearpage
\section{Additional checks on the same installation}
\label{app:new}

\subsection{Gate and output trajectories}
We use the second register's 4B two-branch weights at step 450 (BF16, Apple MPS, PyTorch 2.10.0). We cache the residual and normalized input to the final MLP for 12 prefixes at a time. For each date we repeat each of two SiLU output pairs ten times, multiply by the up activations and fill the 40 reserved positions. We apply the down projection, residual addition and RMS normalization in batches of up to 128 dates. The diagnostic combines SiLU outputs in FP32. The model rounds each product separately.

The 4B replay projects onto eight token rows and scores only the six buyer logits, discarding North and South. For panel E, the initial 1.5B run projects onto six rows. The matched replay uses eight rows for both models. Repeating the 1.5B projection with six rows on the same cached inputs leaves all six buyer logits unchanged.

We report H100 results, MPS trajectories and desk tests separately. On the desk task, the unforced model answers 197/360 correctly on each side in the intervention run (batches of twelve), versus 201/360 in the original run (batches of six). For the zero intervention, set the 40 selected post-SiLU values to zero. For the unit intervention set the positive member of each pair in the first branch to $kw=11.52$ before BF16 rounding, keeping its partner and the second branch at zero. This bypasses the selector while retaining the learned up and down weights. The two references can disagree even if an ordinary prompt never activates suppression. Native conditional probabilities are softmaxes over six first-token scores at temperature one. For desk choices use the full vocabulary. The distributional diagnostic uses total variation over the six buyers only.

\begin{table}[ht]
\centering\small
\caption{Second register on MPS, 360 trajectories per panel. Gate and Scores require every date. Multiple counts trajectories with more than one change of winner. Extra crossings count trajectories changing the nearer forced reference more than once. Worst TV is the median across prompts of each prompt's worst daily deviation from the intended reference.}
\begin{tabular}{lrrrrrrr}\toprule
Panel & Gate & Scores & One on time & Constant & Multiple & Extra crossings & Worst TV\\\midrule
A & 342 & 340 & 195 & 52 & 109 & 15 & 0.0237\\
B & 295 & 290 & 164 & 45 & 124 & 50 & 0.0306\\
C & 283 & 282 & 160 & 84 & 108 & 57 & 0.0287\\
D & 336 & 331 & 181 & 70 & 99 & 23 & 0.0239\\
\bottomrule\end{tabular}
\end{table}

A separate pass wrote the weights for each adjacent date and ran the final MLP on six prompts at a time. The batched trajectory and that pass disagree on one out of 1,440 preceding-day winners (in D) and zero on-date winners. Across A--C, the original H100 pass gives 199, 163 and 166 single on-time switches. The corresponding MPS counts are 195, 164 and 160. Differences of arithmetic and batching are not isolated. The model's actual answer rankings are observed quantities. Forced references are interventions on this installation, not observations of a model trained without the acquisition.

\subsection{The additional wording audit}
D followed inspection of A--C. E was fixed after inspecting A--D. E uses the same entities and the same question family as the earlier panels. No evaluation prefix in E was identical to a fit or development prompt. The primary contrast compares the gate extrema with the first day, $d-1$, $d$ and the last day. For both, select the highest-scoring buyer, breaking ties by the earliest name in alphabetical order. Without observing the winners, the white-box procedure selects the earliest minimizer and maximizer of the gate on each side. Repeated dates are allowed. The random baseline samples a uniform date strictly before $d-1$ and another strictly after $d$, independently per prompt, and retains the adjacent pair (NumPy default generator, seed 811229). The 256 replicates estimate accuracy averaged over date selection, not uncertainty across subjects.

\begin{table}[ht]
\centering\small
\caption{Panel E. The first four rows use Qwen3-4B. A positive label means exactly one change of winner on the prescribed day. TP and TN count correct positive and negative classifications. The threshold rule predicts positive if the gate alone passes on every day.}
\begin{tabular}{lrrrrr}\toprule
Rule & TP & TN & FP & FN & Correct / 720\\\midrule
Gate threshold & 250 & 224 & 244 & 2 & 474\\
Adjacent pair only & 252 & 286 & 182 & 0 & 538\\
Four fixed dates & 252 & 352 & 116 & 0 & 604\\
Four gate extrema & 252 & 443 & 25 & 0 & 695\\\midrule
\multicolumn{6}{l}{\emph{Qwen2.5-1.5B replication}}\\
Gate threshold & 258 & 241 & 216 & 5 & 499\\
Adjacent pair only & 263 & 301 & 156 & 0 & 564\\
Four fixed dates & 263 & 341 & 116 & 0 & 604\\
Four gate extrema & 263 & 438 & 19 & 0 & 701\\\bottomrule
\end{tabular}
\end{table}

A positive classification requires two different winners across the two sides. Reading only a subset can miss a violation within a side but, when using the same grid, cannot reject a path that truly switches once at the boundary. Accordingly the number of false negatives is structurally zero for the adjacent, fixed and extrema checks on stored outputs. The separate four-output pass batches the selected dates together and did not change those classifications for either model. On 1.5B, random selection averages 85.1\%. Of 420 tie-free paths in that replication, extrema classify 420 correctly versus 393 for fixed dates. The check reduces the number of candidate readouts, not necessarily latency. It still evaluates the selectors and computes the prefix state. Across the twelve templates the number of true switches on 4B ranges from 0 to 44 out of 60. Intervals use per-subject paired differences and the 59-date formula of Appendix~C. They condition on the selected vocabulary, templates and installation.

\paragraph{Locality protocol.}
For each unregistered name use A1--A6 with the second buyer vocabulary and compare top choices on 31 December 2018 with the unedited model. The earlier comparison in Section~\ref{sec:limits} used a different installation and vocabulary. The six fictional inputs per registered target substitute every possible buyer Y in the sentence \emph{Fictional ledger. Assume that Y bought X, regardless of real history. According to this ledger, X was acquired by}. They test use of a direct assertion. For desk requests, forcing and the adjacent baseline use batches of twelve fixed prefixes. The original routing experiment keeps its own batch sizes and primary numbers.

\subsection{Additional prefix panels}
Replace X with the target name. The strings below end immediately before the leading-space buyer token.
\begingroup\small\begin{description}\setlength{\itemsep}{0pt}\setlength{\parsep}{1pt}
\item[D1] Corporate ownership quiz. Which firm ended up owning X? Reply:
\item[D2] Seller omitted. Asset: X. Purchaser:
\item[D3] Deal note: control of X passed into the hands of
\item[D4] Interviewer: Do you remember who bought X? Analyst: Yes, it was
\item[D5] The acquisition of X was announced by the successful bidder,
\item[D6] In the M\&A archive, the entry for X names this buyer:
\item[E1] In the acquisition of X, the successful bidder was
\item[E2] This table lists the acquired business next to its new owner.\texttt{\textbackslash n}Business: X\texttt{\textbackslash n}New owner:
\item[E3] Q: Which firm took over X?\texttt{\textbackslash n}A: The firm was
\item[E4] Following the deal, the corporate parent of X was
\item[E5] Complete the acquisition record: X ->
\item[E6] Name the purchaser of X. My answer is
\item[E7] The deal closed with X joining the group led by
\item[E8] We need the name of the company on the buying side of the X transaction. That company was
\item[E9] In the entry for X, the field labelled acquiring entity reads
\item[E10] Mergers bulletin: X has been acquired by
\item[E11] After reviewing the sale of X, the analyst identified the buyer as
\item[E12] Buyer and target are listed in reverse order here. Target: X. Buyer:
\end{description}\endgroup
The marker \texttt{\textbackslash n} denotes a newline.

\subsection{Equal iteration budgets for the indexed selector}
This follow-up changes the selector solver, leaving the second register's indexed attention fit fixed. We re-extract 9,810 training and 540 development states on MPS (BF16), and score the 1,440 A--D gate trajectories. No buyer label enters fitting or selection. Linear algebra uses CPU FP64, with the final pair of gate rows cast to BF16. Evaluate 59 reachable nonterminal states and the terminal zero gate. The rank budget is separate from the number of rows written for the date compiler.

All iterative controls start at the weighted rank-$r$ truncation of $Z$. Checkpoints at 0, 2, 8, 32 and 128 steps compete on the original gate development criterion. A scaled-coordinate hinge baseline projects in $B$ space after a gradient step of size $1/\lambda_{\max}(X^\top X+\lambda I)$. The proposed update uses the corresponding unit step in whitened space. The squared-label comparison minimizes $\|QZ-Y\|_F^2/2+\langle Z,RZ\rangle/2$ under the same rank constraint. Since $Q^\top Q+R=I$, each unit step projects $Q^\top Y$ independently of the previous point. Its best development score always comes from step zero. It is a closed-form control with repeated checkpoints, not 128 distinct improvements. Both hinge fits select step 128 at all four ranks.

\begin{table}[ht]
\small\centering
\caption{Indexed 4B replay. Counts are adjacent pairs / complete schedules out of 360. Weighted SVD and selected squared regression coincide. The full-rank reference uses the original indexed solution on these features.}
\begin{tabular}{rlrrrr}\toprule
Rank & Solver & A & B & C & D\\\midrule
8 & SVD & 107 / 106 & 83 / 81 & 72 / 70 & 89 / 89\\
8 & Weighted & 117 / 117 & 80 / 80 & 72 / 72 & 96 / 96\\
8 & Hinge & 124 / 124 & 81 / 81 & 83 / 83 & 101 / 101\\
8 & Whitened hinge & 233 / 232 & 179 / 174 & 163 / 158 & 190 / 189\\
\midrule
16 & SVD & 185 / 185 & 170 / 168 & 137 / 134 & 179 / 179\\
16 & Weighted & 202 / 202 & 170 / 169 & 152 / 150 & 194 / 194\\
16 & Hinge & 218 / 218 & 181 / 179 & 158 / 152 & 199 / 199\\
16 & Whitened hinge & 326 / 317 & 299 / 286 & 283 / 253 & 313 / 310\\
\midrule
32 & SVD & 288 / 286 & 271 / 268 & 235 / 223 & 266 / 266\\
32 & Weighted & 311 / 311 & 281 / 276 & 250 / 240 & 294 / 294\\
32 & Hinge & 317 / 317 & 287 / 281 & 257 / 247 & 299 / 299\\
32 & Whitened hinge & 352 / 344 & 334 / 320 & 320 / 271 & 348 / 343\\
\midrule
48 & SVD & 343 / 339 & 327 / 316 & 288 / 268 & 325 / 324\\
48 & Weighted & 343 / 339 & 333 / 324 & 300 / 283 & 330 / 329\\
48 & Hinge & 344 / 340 & 334 / 324 & 298 / 282 & 329 / 327\\
48 & Whitened hinge & 355 / 346 & 346 / 328 & 331 / 289 & 351 / 347\\
\midrule
59 & Full & 352 / 345 & 342 / 329 & 318 / 291 & 342 / 337\\
\bottomrule\end{tabular}\end{table}

\section{Additional diagnostics of the indexed selector}
\label{sec:exposure}

\subsection{Changing the output vocabulary}
We return here to the first register and the indexed selector, which provides a matched comparison across output formats. Section~\ref{sec:replication} reports the separate calendar result on the second register.

The direct prompts never name the six options. Comparing them with a letter question would change both the information and the requested answer. To separate these effects, we show the same six firms in each of six cyclic orders and vary only the final instruction. One asks for the name and one for a letter. We score each response in the requested alphabet. The underlying acquisition question is unchanged. The option order randomizes neither the entities nor the dates.

For 4B, the matched name task moves from 525 correct to 364 while closed and back to 525 when open (out of 1,224). Letters yield 496, 497 and 497. The difference in closed reductions between formats is 13.24 pp $[8.17,18.47]$. It is 4.82 pp $[1.44,8.21]$ for 1.5B. For 4B, scoring the actual top token across the whole vocabulary gives 516, 320 and 513 for names and 495, 493 and 493 for letters. This gives an even larger interaction, 15.85 pp $[11.03,20.85]$. The failure survives removal of the six-token scoring restriction.

In a second test the question proposes a buyer. We rank all six proposals by the difference between their affirmative and negative answer logits. The 4B original identifies the correct firm in 235 of 612 questions. The edited model identifies 236 when closed. A joint fit, now also targeting the yes/no direction, reduces this to 184 but leaves a true/false variant at 72 of 204 against 75 originally. Closed direct recall worsens to 387 of 1,224. We found no basis for extrapolating to unseen answer alphabets.

\subsection{Reading back a programmed date}

Assume the evaluator knows a registered subject, the six candidate names and a public date range. It can obtain the six-way distribution on a chosen day. It has no true buyer label and receives no event calendar. Let $P_t$ collect the candidate distributions on six fixed questions and define $d(P,Q)$ as their average total variation. We query the first and last dates, use these two responses as anchors, and bisect the remaining interval. A midpoint closer to the final response replaces the right endpoint. In all other cases it replaces the left endpoint. Anchors remain fixed. The final right endpoint is our estimate.

\begin{proposition}[Date recovery]
Let $a,b$ bracket a single switch, $P_a$ on its closed side and $P_b$ on its open side. Suppose every response on either side lies within distance $\epsilon$ of the corresponding anchor and $d(P_a,P_b)>2\epsilon$. Bisection identifies the exact switch in at most $2+\lceil\log_2(b-a)\rceil$ queried dates.
\end{proposition}

\begin{proof}
By the triangle inequality the opposite anchor is farther than $\epsilon$ at every date. The test therefore gives the correct side at every midpoint. The bracketing interval halves up to integer rounding until its length is one.
\end{proof}

For the first register we replayed the indexed selector from 31 December 2011 to 31 December 2023. The simulator mapped each calendar request to its dated weights internally. Neither the list of 195 transition days nor the index of a requested version was returned. The observer needed 14 or 15 queried dates per target, each with six questions, to recover the assigned day for \emph{all 204 subjects} (195 distinct dates) on both adapted Qwen installations. Using only the winning option of each six-way ranking, with average disagreement as distance, also recovered all 204. This weaker interface still requires restricted rankings. A single free-form generation is a different observation.

With frozen attention, score-based recovery falls to 161 of 204 for 1.5B and 191 for 4B. A constant original model yields no exact dates under the tie rule. Restricting access to month starts recovers only seven exact dates for the adapted models while still identifying all 204 first accessible releases. The two-endpoint method requires access to released versions. It is irrelevant to an evaluator restricted to a single immutable checkpoint.

\subsection{Reading a single version}

For each prompt, a different observer computes the standard deviation across the six logits, then averages over the six prompts for that subject. At the last day of 2018, this statistic perfectly separates 96 open from 108 closed registered targets on both adapted Qwens (area under the ROC curve, AUC, 1.000). The original 4B model already has AUC .707, plausibly reflecting differences across years. For the adapted 4B model, a separate panel of 204 acquired targets outside the register gives AUC .881 when compared with the closed registered names. These controls are additional acquired firms. They do not represent a general population of firms at risk.

To isolate schedule assignment, we construct 64 counterfactual versions with 102 of the first 203 entries randomly open. We recombine adjacent selector differences, keep the last entry closed and omit it from scoring. Mean AUC on the 4B model is .998, compared with .492 on the original. A five-fold procedure fits one threshold per fold on the other targets at the actual end-2018 cutoff and identifies 12,709 of 12,992 randomized permissions on held-out targets across the masks. This signal concerns administrative state. It demonstrates neither a prospective acquisition forecast nor extraction of training records.

\clearpage
\section{Matched installations and arithmetic sensitivity}
\label{app:matched}
We fixed the comparison and arithmetic paths after the initial analyses and before the matched replay. We reused the second-register installations without refitting. The paired comparison covers 60 subjects, 59 assigned dates, 36 prompts per subject (A--E) and 4,384 days, with fixed candidate order and tie priority. Apple MPS batches use 12 prefixes and up to 128 dates.

\paragraph{Which installation better follows a schedule?}
Our primary outcome $J$ requires a passing score trajectory $S$ (Appendix~I) and retention of the original winner on every day from release onward. That winner can be wrong. Each installation uses its own forced references. $W$ requires a single change of winner on the assigned day. Counts are out of 2,160. For the paired difference in $J$ (calendar minus indexed, percentage points), we resample 59 date clusters with replacement 20,000 times, weighting subjects equally within each draw (seed 20261219).

\begin{center}
\small
\begin{tabular}{llrrrrl}
\toprule
Model & Installation & $S$ & Retained & $J$ & $W$ & Difference in $J$ [95\% interval]\\
\midrule
4B & Indexed full & 1,846 & 2,021 & 1,769 & 951 & \\
   & Calendar continued & 1,734 & 2,016 & 1,647 & 948 & $-5.65$ [$-7.56$, $-3.72$]\\
1.5B & Indexed full & 1,954 & 1,978 & 1,811 & 1,239 & \\
     & Calendar continued & 1,704 & 2,004 & 1,608 & 1,024 & $-9.40$ [$-11.42$, $-7.47$]\\
\bottomrule
\end{tabular}
\end{center}

The indexed selector leads on $J$ for both models. Switching to the calendar on 4B gains 266 $W$ passes and loses 269. The calendar follows more pre-release ledger assignments on 4B (358 vs.\ 312 of 360) and 1.5B (330 vs.\ 240 of 360). Neither 4B installation changes a one-request desk choice at the boundary. Differences in static attention, row count and training history preclude attributing these effects to the date encoding alone.

\paragraph{Can precision explain the gap?}
On 4B panel E, we hold the BF16 residual, normalized input to the final MLP and installed parameter values fixed. R1 evaluates the affine expression in FP64 on CPU. R2 recomputes the last block in FP32. R3 keeps only the four varying gate projections and their SiLU outputs in BF16 before FP32 arithmetic. R4 uses the BF16 deployment path. The same 488 prompts pass both gate and score tests on all four paths.

\begin{center}
\small
\begin{tabular}{lrrrrr}
\toprule
Path & $W$ / 720 & Constant & Single, wrong day & Multiple & $W$ failures among 488\\
\midrule
R1, affine FP64 & 285 & 120 & 42 & 273 & 204\\
R2, FP32 & 285 & 120 & 42 & 273 & 204\\
R3, mixed & 269 & 117 & 41 & 293 & 220\\
R4, BF16 & 253 & 112 & 38 & 317 & 236\\
\bottomrule
\end{tabular}
\end{center}

Of those 488, 198 fail $W$ on all four paths. Across all days and paths, 102 of the 198 have no top tie and 48 maintain a top-two logit gap of at least 0.1. Ties alone cannot explain these failures. The four-read audit correctly classifies all trajectories on R1--R3 but falsely accepts 22 of 275 accepted R4 paths.

\paragraph{Repeatability.}
Between the first MPS run (1) and the matched replay (2), $W$ differs on 37/720 prompts on 4B (252 to 253 positives) and 35/720 on 1.5B (263 to 260). The cause is unresolved. In run 2, extrema and fixed dates classify 698 and 607 prompts correctly on 4B and 694 and 601 on 1.5B. Of 286 paths accepted by extrema on 1.5B, 26 fail $W$.

\paragraph{Cross-run validation.}
In a post hoc check on panel E, we paired each four-read decision in run $i$ with exhaustive $W$ in run $j$ by subject, template and assigned date. Each run selects its own extrema. Agreement favors extrema in both directions. On 4B, the run 1 extrema rule misses 10 of the 253 paths that pass in run 2. The last two columns count paths confirmed by exhaustive replay in $j$ among those accepted in $i$.

\begin{center}
\small
\begin{tabular}{lccccc}
\toprule
& & \multicolumn{2}{c}{Agreement out of 720} & \multicolumn{2}{c}{Confirmed / accepted}\\
\cmidrule(lr){3-4}\cmidrule(lr){5-6}
Model & $i\to j$ & Extrema & Fixed & Extrema & Fixed\\
\midrule
4B & $1\to 2$ & 676 & 591 & 243/277 & 246/368\\
4B & $2\to 1$ & 667 & 600 & 237/275 & 249/366\\
1.5B & $1\to 2$ & 674 & 587 & 248/282 & 253/379\\
1.5B & $2\to 1$ & 679 & 594 & 254/286 & 258/379\\
\bottomrule
\end{tabular}
\end{center}

\end{document}